\documentclass[10pt]{article}

\usepackage[textwidth=5.5in,textheight=9.0in,centering]{geometry}
\usepackage{amsmath,amssymb,amsthm,array}
\usepackage{graphicx,xcolor}
\usepackage[numbers,sort&compress]{natbib}
\usepackage{fancyhdr}
\usepackage[colorlinks=true,citecolor=blue!55!black,linkcolor=blue!55!black,urlcolor=blue!55!black]{hyperref}

\allowdisplaybreaks
\newcommand{\toprule}{\hline\noalign{\smallskip}}
\newcommand{\midrule}{\noalign{\smallskip}\hline\noalign{\smallskip}}
\newcommand{\bottomrule}{\noalign{\smallskip}\hline}
\newcommand{\bl}[2]{\shortstack{#1\\[-1pt]#2}}
\newcommand{\tx}{{\times}}

\newtheorem{theorem}{Theorem}
\newtheorem{proposition}{Proposition}

\title{\textbf{Resolving Variational Antiparallel Equilibrium and Curvature Bottlenecks in Deep Biharmonic PDEs}}
\author{
  Kunjian Wang\thanks{\texttt{ai.conditioner0@gmail.com}} \\
  Beijing Computational Science Research Center
}
\date{}

\begin{document}
\maketitle
\thispagestyle{plain}

\begin{abstract}
Training Deep Ritz neural solvers on fourth-order biharmonic partial differential equations (PDEs) stalls or diverges under severe operator ill-conditioning ($\kappa^2$ growth) and stiff boundary penalties ($\beta \in [10^4, 10^6]$). Across $729$ double-precision (\texttt{float64}) pure-JAX runs over nine 2D and 3D linear and nonlinear biharmonic formulations under an $11.2\;\mathrm{GiB}$ memory-constrained scaling budget, we establish four mechanistic and algorithmic results. First, spectral diagnostics prove that Euler--Lagrange force balance forces interior and boundary gradients into an antiparallel equilibrium ($\cos \to -1$), destroying multi-task gradient surgeries (\textsc{ConFIG}, \textsc{PCGrad}) while natural-gradient preconditioning lifts secondary curvature ($\lambda_{10}$) by $3{,}136\times$ over \textsc{Adam}. Second, we derive exact $O(\beta^{-1})$ penalty floors, transient below-floor crossover, premature \textsc{VarPro} collapse, and $O(d^2)$ Hard-BC corner drift. Third, combining \textsc{SPRING} and Woodbury/Nystr\"om natural gradients with overlapping subspace cycling, $256$-point chunked \texttt{jacrev} ($11.7\times$ VRAM reduction, $O(p_{\mathrm{sub}}N_{\mathrm{tot}}r+r^3)$ scaling), and a deterministic probe tail-guard eliminates late-stage drift and lets skip-free \texttt{Plain-MLP} match \texttt{RitzNet} at $3.1\times$ lower 3D memory. Fourth, \textbf{Functional Variational ALM (\texttt{F-ALM})} replays frozen stage checkpoints via shifted boundary targets that leave the Gauss--Newton matrix invariant, geometrically breaking $O(\beta^{-1})$ floors alongside its static-linear single-shot SVD specialization (\texttt{Frozen-ALM}). On a cubic nonlinear biharmonic PDE ($\Delta^2 u + 40 u^3 = f$) where \texttt{Frozen-ALM} cannot apply, and under zero-teacher cold starts, \texttt{Neural F-ALM} outperforms baselines by $12.4\times$--$28.9\times$ ($p < 0.008$).
\end{abstract}

\section{Introduction}

Variational minimization via the Deep Ritz Method~\citep{e2018deepritz} casts fourth-order biharmonic equations as second-order interior Laplacian functionals, avoiding fourth-order autodiff while remaining exposed to squared conditioning $\kappa(\Delta^2)\approx\kappa(\Delta)^2$ and stiff boundary penalties $\beta \gg 1$. When first-order optimizers (\textsc{Adam}), structured preconditioners (\textsc{Muon}, \textsc{SOAP}), or conflict-free gradient surgeries (\textsc{PCGrad}, \textsc{ConFIG}) are applied to residual-free MLPs at stiffness $\beta \in [10^4, 10^5]$, accuracy stalls around $10^{-1}$--$10^{-3}$ or diverges catastrophically. Prior studies frequently conflate optimization geometry, architectural skip connections, and finite-$\beta$ variational bias, leaving open five critical questions: (i) why gradient surgeries fail under penalized variational force balance; (ii) whether residual skip trees (\texttt{RitzNet}) remain necessary once energy curvature is properly preconditioned; (iii) how to suppress stochastic late-stage drift in Gauss--Newton solves; (iv) how second-order solvers scale to 3D and $N_{\mathrm{tot}}\ge 2{,}048$ within an $11.2\;\mathrm{GiB}$ memory ceiling; and (v) how to resolve Hard-BC $O(d^2)$ corner nullspaces, multiply-connected cold traps, teacher-pretraining dependence, and nonlinear fourth-order PDEs without auxiliary multiplier networks.

\paragraph{Contributions.} Backed by $729$ pure-JAX \texttt{float64} experiments and spectral diagnostics across nine 2D and 3D biharmonic benchmarks, we deliver four contributions:
\begin{itemize}
    \item \textbf{Theoretical \& Spectral Diagnosis (Theorems~1--2, Propositions~1--3):} We derive exact $O(\beta^{-1})$ penalty floors with transient below-floor crossover (Theorem~\ref{thm:floor}), prove that Euler--Lagrange force balance induces $\cos(g_{\mathrm{int}}, g_{\mathrm{bc}})\to -1$ that destroys \textsc{ConFIG}/\textsc{PCGrad} (Proposition~\ref{prop:antiparallel}), characterize premature \textsc{VarPro} collapse and Hard-BC $O(d^2)$ nullspaces, and prove geometric penalty-floor annihilation via dual replay (Theorem~\ref{thm:falm}).
    \item \textbf{Memory-Bounded Natural Gradients:} Building on \textsc{SPRING}~\citep{goldshlager2024spring}, exact Woodbury duality, and Nystr\"om sketching~\citep{guzman2025improving,frangella2023randomized}, we pair overlapping subspace round-robin cycling with $256$-point chunked \texttt{jacrev} ($11.7\times$ VRAM reduction), $O(p_{\mathrm{sub}}N_{\mathrm{tot}}r + r^3)$ Nystr\"om solves, guarded \textsc{VarPro}, and a deterministic tail probe-guard so skip-free \texttt{Plain-MLP} matches \texttt{RitzNet} at $3.1\times$ lower 3D VRAM.
    \item \textbf{Dual Realizations of Multiplier-Free \texttt{F-ALM}:} Without multiplier networks, \texttt{Neural F-ALM} replays frozen snapshots via shifted boundary targets preserving the Gauss--Newton matrix, while \texttt{Frozen-ALM} specializes Theorem~\ref{thm:falm} to single-shot SVD for static linear operators.
    \item \textbf{Linear, Nonlinear \& Zero-Teacher Validation:} Across nine 2D/3D benchmarks against \textsc{Adam}, \textsc{Muon}, \textsc{SOAP}, \textsc{PCGrad}, \textsc{ConFIG}, \textsc{L-BFGS-B}, \textsc{ANaGRAM-SVD}, and literature embeddings (\texttt{FAN}, \texttt{SFLI}, \texttt{LPINNs}, \texttt{PirateNets}), we establish zero-teacher cold-start invariance and $12.4\times$--$28.9\times$ gains on nonlinear cubic biharmonic PDEs where linear \texttt{Frozen-ALM} cannot apply.
\end{itemize}

\section{Related Work}

\paragraph{Deep Ritz, Random Features \& Variational Embeddings.} \citet{e2018deepritz} formulated variational energy minimization on \texttt{RitzNet}, motivating second-order preconditioning for PDEs~\citep{muller2023achieving,guzman2025improving}. Orthogonally, specialized input/hidden structures address spectral bias and deep trainability: Modified MLPs~\citep{wang2021modifiedmlp}, adaptive residual gates (\textsc{PirateNets})~\citep{wang2024piratenets}, anchored hyperplanes (\textsc{SFLI})~\citep{tang2025sfli}, Fourier layer branches (\textsc{FAN})~\citep{dong2025fan}, and radial localization (\textsc{LPINNs})~\citep{chawla2026lpinns}, while \textsc{Frozen-PINN}~\citep{datar2026frozen} solves fixed random bases via SVD. Rather than proposing another network layer, we evaluate compatibility of these embeddings inside our curvature solver and cast Theorem~\ref{thm:falm} into both gradient-trained \texttt{Neural F-ALM} and static-linear \texttt{Frozen-ALM}.

\paragraph{Gradient Alignment \& Conflict Surgery.} Multi-task gradient surgeries such as \textsc{PCGrad}~\citep{yu2020pcgrad} and \textsc{ConFIG}~\citep{liu2025config} enforce positive inner products against competing loss gradients, while \citet{rathore2024challenges} and \citet{wang2025alignment} analyzed spectral ill-conditioning in strong-form PINNs and \citet{jeong2025las} stabilized collocation sampling. Here we prove Euler--Lagrange antiparallelism ($\cos\to -1$) in weak penalized Deep Ritz energies and stabilize RQMC quadrature~\citep{roberts2018unreasonable} via deterministic probe tail-guards.

\paragraph{Curvature Sketching.} Second-order PDE solvers include \textsc{ENGD}~\citep{muller2023achieving}, \textsc{ANaGRAM}~\citep{schwencke2025anagram}, \textsc{KFAC}~\citep{dangel2024kfac}, \textsc{SPRING}~\citep{goldshlager2024spring}, Sketchy NG~\citep{mckay2025sketchy}, and Randomized Nystr\"om ENGD~\citep{frangella2023randomized,guzman2025improving}. Building on \citet{goldshlager2024spring} and \citet{guzman2025improving}, we resolve fourth-order bottlenecks ($O(\kappa^2)$, nested-Hessian memory overflow, and tail drift) via chunked \texttt{jacrev}, subspace cycling, pure-JAX \textsc{L-BFGS}~\citep{byrd1995lbfgs} polishing, and \texttt{F-ALM}, benchmarking against \textsc{ANaGRAM-SVD}, \textsc{Muon}~\citep{jordan2024muon}, \textsc{SOAP}~\citep{vyas2025soap}, and \textsc{L-BFGS-B}.

\section{Mathematical Foundations \& Theoretical Analysis}

\subsection{Penalized Variational Biharmonic Formulations}
On a bounded Lipschitz domain $\Omega\subset\mathbb{R}^d$ ($d\in\{2,3\}$) with outward normal $\mathbf{n}$, fourth-order biharmonic problems $\Delta^2 u = f$ admit second-order variational energies:
\begin{align}
\mathcal{E}_{\beta}^{\mathrm{Nav}}(u) &= \int_{\Omega}\!\Big(\frac{1}{2}(\Delta u)^2 - fu\Big)\,dx + \beta\!\int_{\partial\Omega}(u-g_0)^2\,ds, \label{eq:nav_func} \\
\mathcal{E}_{\beta_1,\beta_2}^{\mathrm{Cl}}(u) &= \int_{\Omega}\!\Big(\frac{1}{2}(\Delta u)^2 - fu\Big)\,dx + \beta_1\!\int_{\partial\Omega}u^2\,ds + \beta_2\!\int_{\partial\Omega}(\partial_{\mathbf{n}}u)^2\,ds, \label{eq:cl_func}
\end{align}
where $\mathcal{E}_\beta^{\mathrm{Nav}}$ enforces $\Delta u = 0$ naturally on $\partial\Omega$ and replaces $u=g_0$ with $\partial_{\mathbf{n}}(\Delta u)=2\beta(u-g_0)$, while $\mathcal{E}_{\beta_1,\beta_2}^{\mathrm{Cl}}$ enforces clamped conditions ($\beta_2=0.1\beta_1$) unless represented identically by a signed distance ansatz $u_\theta = d(x)\tilde{u}_\theta$.

\begin{figure}[t]
    \centering
    \includegraphics[width=0.96\textwidth]{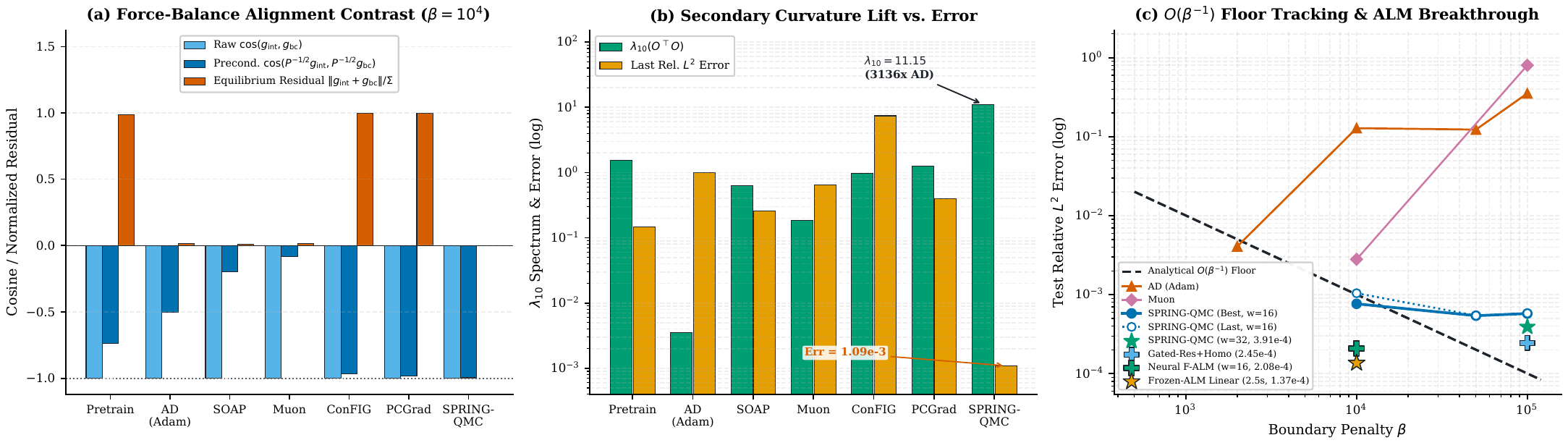}
    \caption{Mechanistic alignment diagnostics on Disk Navier ($\beta=10^4$, $w=16$, \texttt{Plain-MLP}). \textbf{(a)} Force-balance alignment: $\cos(g_{\mathrm{int}},g_{\mathrm{bc}})\to -1$ destroys \textsc{ConFIG}/\textsc{PCGrad}, whereas \textsc{SPRING-QMC} aligns in the curvature metric ($\cos_{\mathrm{pre}}=-0.9965$). \textbf{(b)} Secondary curvature $\lambda_{10}$ rises $3{,}136\times$ over \textsc{Adam}. \textbf{(c)} \texttt{Neural F-ALM} ($2.08\times 10^{-4}$) and linear \texttt{Frozen-ALM} ($1.37\times 10^{-4}$) shatter the $\beta=10^4$ floor.}
    \label{fig:fig1}
\end{figure}

\subsection{Exact Penalty Floors, Antiparallel Breakdown \& Functional ALM}

\begin{theorem}[Exact $O(\beta^{-1})$ Penalty Floors \& Transient Crossover]
Let $u^*$ solve $\Delta^2 u^* = f$ in $\Omega$ and $u^*_\beta = \arg\min_{u\in H^2(\Omega)} \mathcal{E}_\beta(u)$.
\begin{enumerate}
    \item On the 2D unit-disk Navier problem ($\Omega=B_1(0)$, $f\equiv 1$, $u^*(r)=\frac{(1-r^2)(3-r^2)}{64}$), $u^*_\beta(r) = u^*(r) + \frac{1}{4\beta}$, yielding $J_\beta^* = -\frac{\pi}{96}-\frac{\pi}{8\beta}$ and exact relative $L^2$ error floor $\mathrm{Floor}_{\mathrm{Disk}}(\beta) = \frac{16}{\beta\sqrt{38/15}} \approx \frac{10.0525}{\beta}$. On the 3D unit-ball Navier plate, $\mathrm{Floor}_{\mathrm{Ball}}(\beta) = \frac{20.8117}{\beta}$; on the 2D clamped disk, $u^*_{\beta_1,\beta_2}(r) = \frac{(1-r^2)^2}{64} + \frac{1-r^2}{32(1+\beta_2)} + \frac{1}{4\beta_1}$.
    \item \textbf{Transient Crossover:} Along descent from boundary-homogeneous initializations ($u_0|_{\partial\Omega}=0$), Gauss--Newton matches $\Delta u\approx\Delta u^*$ before boundary values lift to $+\frac{1}{4\beta}$, so trajectories transiently pass closer to $u^*$ (\texttt{Best} $< \mathrm{Floor}(\beta)$) while $\mathcal{E}_\beta(u_t) > J_\beta^*$ before converging onto $u^*_\beta$ at \texttt{Last}.
\end{enumerate}
\label{thm:floor}
\end{theorem}

\begin{proposition}[Antiparallel Force-Balance Equilibrium \& Conflict Projection Failure]
Let $g_{\mathrm{int}}=\nabla_\theta E_{\mathrm{int}}$ and $g_{\mathrm{bc}}=\nabla_\theta E_{\mathrm{bc}}$ for $\mathcal{E}_\beta = E_{\mathrm{int}} + E_{\mathrm{bc}}$. Near stationary force balance $g_{\mathrm{int}}+g_{\mathrm{bc}}=\mathbf{0}$, $g_{\mathrm{int}}\approx -c\,g_{\mathrm{bc}}$ ($c\approx 1$, $\cos(g_{\mathrm{int}},g_{\mathrm{bc}})\to -1$). Any gradient surgery choosing $v$ with $\langle v,g_{\mathrm{int}}\rangle\ge 0$ and $\langle v,g_{\mathrm{bc}}\rangle\ge 0$ annihilates equilibrium traction along $g_{\mathrm{int}}-g_{\mathrm{bc}}$; under {\normalfont\textsc{PCGrad}} or {\normalfont\textsc{ConFIG}} ($\psi\to\pi$), updates collapse along $\nabla\mathcal{E}_\beta$ or inject orthogonal norm drift ($\|g_{\mathrm{bc}}\|/\|g_{\mathrm{int}}\|\gg 1$).
\label{prop:antiparallel}
\end{proposition}

\begin{theorem}[Geometric Penalty-Floor Annihilation via Functional Variational ALM]
Let $\mathcal{D}_k = \{(w_{u,j}, w_{dn,j}, u^{(j)})\}_{j=0}^{k-1}$ denote converged snapshots with dual weights $w_{u,j}=\eta\beta_1^{(j)}$, $w_{dn,j}=\eta\beta_2^{(j)}$ ($\eta\in(0,1]$). Defining shifted targets
\begin{equation}
\tilde{g}_0^{(k)} = g_0 - \frac{1}{\beta_1^{(k)}}\sum_{j=0}^{k-1} w_{u,j}\big(u^{(j)}-g_0\big), \qquad
\tilde{g}_1^{(k)} = -\frac{1}{\beta_2^{(k)}}\sum_{j=0}^{k-1} w_{dn,j}\,\partial_{\mathbf{n}}u^{(j)},
\label{eq:falm_targets}
\end{equation}
minimizing $\mathcal{E}^{(k)}$ leaves the Gauss--Newton matrix $G=O^\top O$ invariant without auxiliary multiplier networks and contracts exact bias geometrically at moderate $\beta$: $\|u^{(k)}-u^*\|_{L^2(\Omega)} = (1-\eta)^k\mathrm{Floor}(\beta)$ (Navier) and $O(\beta_2^{-(k+1)})$ (Clamped, $\eta=1$).
\label{thm:falm}
\end{theorem}

We further prove two degeneracy results in Appendix~\ref{app:proofs} (Propositions~\ref{prop:varpro}--\ref{prop:hardbc}): naive step-0 output-head \textsc{VarPro} collapses $\|w_{\mathrm{out}}\|\to 0$ under noisy high-frequency hidden curvatures $\|\Delta\Phi\|_F^2\gg\|\Phi\|_F^2$, and distance-factored Hard-BC ans\"atze attenuate boundary-corner Jacobian rows by $O(d(x)^2)$, causing stochastic Gauss--Newton nullspace drift cured by deterministic \textsc{L-BFGS} polishing.

\section{Methodology: Subspace SPRING-QMC \& \texttt{F-ALM}}
\label{sec:method}

\begin{table}[t]
\centering
\caption{Per-step time and peak Jacobian memory across optimizer families ($C=256$ chunk, Nystr\"om rank $r$).}
\label{tab:complexity}
\scriptsize
\renewcommand{\arraystretch}{1.05}
\setlength{\tabcolsep}{2.5pt}
\begin{tabular}{@{} >{\raggedright\arraybackslash}p{0.27\textwidth} >{\raggedright\arraybackslash}p{0.26\textwidth} >{\raggedright\arraybackslash}p{0.24\textwidth} >{\raggedright\arraybackslash}p{0.19\textwidth} @{}}
\toprule
Method Family & Linear Solve / Step Cost & Peak Curvature Memory & Handles $O(\kappa^2)$? \\
\midrule
1st-Order (\textsc{Adam}, \textsc{Muon}, \textsc{SOAP}) & $O(p\,N_{\mathrm{tot}} + \sum_\ell d_\ell^3)$ & $O(p + \sum_\ell d_\ell^2)$ & Brittle ($\beta\ge 10^4$) \\
Deterministic Quasi-Newton (\textsc{L-BFGS-B}) & $O(p\,N_{\mathrm{fix}} + m_{\mathrm{cor}}p)$ & $O(m_{\mathrm{cor}} p)$ & Plateaus $O(10^{-3}\text{--}10^{-2})$ \\
Full-Network Exact \textsc{ENGD} / \textsc{ANaGRAM} & $O(p^2 N_{\mathrm{tot}} + p^3)$ & $O(N_{\mathrm{tot}} p + p^2)$ & Yes (OOM if $p \gg 3\text{k}$) \\
\textbf{Subspace Woodbury SPRING-QMC} & $O(p_{\mathrm{sub}} N_{\mathrm{tot}}^2 + N_{\mathrm{tot}}^3)$ & $O((C+N_b)p_{\mathrm{sub}} + N_{\mathrm{tot}}^2)$ & \textbf{Yes} ($N_{\mathrm{tot}}\le 1536$) \\
\textbf{Chunked Nystr\"om--Woodbury} & $O(p_{\mathrm{sub}} N_{\mathrm{tot}} r + p_{\mathrm{sub}}r^2 + r^3)$ & $O((C+N_b)p_{\mathrm{sub}} + N_{\mathrm{tot}} r)$ & \textbf{Yes} ($N_{\mathrm{tot}}\ge 2048$, 3D) \\
\bottomrule
\end{tabular}
\end{table}

\subsection{Chunked Residual Jacobian \& Woodbury--Nystr\"om Solvers}
Let $\theta_s \in \mathbb{R}^{p_{\mathrm{sub}}}$ denote the active overlapping parameter subspace $\mathcal{S}_{m_t}$. We construct the weighted Gauss--Newton Jacobian and adaptive damping as
\begin{equation}
O_{\mathrm{Nav}} = \begin{bmatrix} \sqrt{|\Omega|/N_i}\, J_{\Delta u} \\ \sqrt{2\beta|\partial\Omega|/N_b}\, J_{u|_{\partial\Omega}} \end{bmatrix} \in \mathbb{R}^{N_{\mathrm{tot}}\times p_{\mathrm{sub}}}, \qquad
\lambda = \gamma_t \max\!\left(\frac{\|O\|_F^2}{p_{\mathrm{sub}}},\, 10^{-6}\right) + 10^{-8},
\label{eq:gn_jac_damp}
\end{equation}
appending $\sqrt{2\beta_2|\partial\Omega|/N_b}\, J_{\partial_{\mathbf{n}}u|_{\partial\Omega}}$ for clamped plates. Whenever $N_i > 512$ (2D) or $N_i > 256$ (3D), partitioning $x_{\mathrm{int}}$ into $256$-point blocks inside \texttt{jax.lax.map} cuts peak reverse-mode Hessian VRAM by $11.7\times$ ($8{,}398\to 718\;\mathrm{MiB}$ on Disk $w=16$) with identical gradients. Incorporating full-network \textsc{SPRING} momentum $m_{\mathrm{full}}$, we solve $(O^\top O + \lambda I_{p_{\mathrm{sub}}})\phi_t = -g_t + \lambda\mu_t m_{\mathrm{full}}[\mathcal{S}_{m_t}] \equiv \mathbf{b}_t$ via Cholesky when $p_{\mathrm{sub}}\le N_{\mathrm{tot}}$, or via exact Woodbury duality and Randomized Nystr\"om sketching ($V=O\Xi$, $Y=O^\top V$, $W_{\mathrm{sym}} + \nu I_r = E\Sigma E^\top$, $U=YE\Sigma_+^{-1/2}$):
\begin{equation}
\phi_t^{\mathrm{Wood}} = \frac{1}{\lambda}\Big[\mathbf{b}_t - O^\top (O O^\top + \lambda I_{N_{\mathrm{tot}}})^{-1} (O \mathbf{b}_t)\Big], \qquad
\phi_t^{\mathrm{Nys}} = \frac{1}{\lambda}\Big[\mathbf{b}_t - U (U^\top U + \lambda I_r)^{-1} (U^\top \mathbf{b}_t)\Big],
\label{eq:wood_nys}
\end{equation}
reducing dual solve scaling from $O(N_{\mathrm{tot}}^3)$ to $O(p_{\mathrm{sub}}N_{\mathrm{tot}}r + r^3)$ (Table~\ref{tab:complexity}).

\subsection{Tail Probe-Guard, Safe-VarPro, Cycling \& RQMC}
For linear energies, \textsc{Safe-VarPro}~\citep{golub1973varpro} solves the closed-form linear output-head system $\mathbf{c}=[w_{\mathrm{out}};b_{\mathrm{out}}]$ every 5 steps,
\begin{equation}
\left(\frac{|\Omega|}{N_i} A^\top A + \frac{2|\partial\Omega|\beta}{N_b} B^\top B + \rho I\right)\mathbf{c} = \frac{|\Omega|}{N_i} F^\top \mathbf{f} + \frac{2|\partial\Omega|\beta}{N_b} B^\top \mathbf{g},
\label{eq:safe_varpro}
\end{equation}
requiring bounded head norms and strict probe-energy decrease. To suppress stochastic Gauss--Newton tail variance without leaking test data, we couple four mechanisms detailed in Algorithm~1 and Appendix~\ref{app:method}: (i) a deterministic holdout tail-guard ($t\ge 0.60T$) accepting line-search candidates only when guard energy strictly decreases; (ii) cosine step-ceiling decay paired with linear momentum tapering ($\mu=0.80\to 0.40$ on $t\ge 0.85T$) and $0.90/0.10$ tail EMA; (iii) 10-step round-robin cycling across overlapping parameter regimes (empirically matching bandit heuristics at zero overhead); and (iv) Cranley--Patterson $R_2$/$R_3$ RQMC quadrature~\citep{roberts2018unreasonable} disjoint from i.i.d.\ validation and $40{,}000$-point test sets.

\begin{figure}[t]
\centering
\fbox{\begin{minipage}{0.96\textwidth}
\footnotesize
\textbf{Algorithm 1: Chunked Woodbury--Nystr\"om Subspace SPRING-QMC}
\label{alg:spring}
\vspace{2pt}
\hrule
\vspace{3pt}
\textbf{Input:} Initial $\theta_0$ (Xavier cold start or pretrained), regimes $\{\mathcal{S}_m\}_{m=1}^M$ (excluding \texttt{linearOut} under linear \textsc{VarPro}; including \texttt{linearOut} for nonlinear PDEs), guard batch $(x_{g,i}, x_{g,b})$, RQMC batch $(x_i, x_b)$, $\mu_0=0.80$, $\alpha_{\min}=0.03$, Nystr\"om rank $r_{\mathrm{ny}}\ge 0$. \\
\textbf{1.} $m_{\mathrm{full}}\leftarrow \mathbf{0}$, $\gamma\leftarrow 10^{-3}$; run Safe-\textsc{VarPro} (linear PDEs after warmup); record probe loss $\mathcal{E}_{\mathrm{det}}$. \\
\textbf{2.} \textbf{for} $t=0,\dots,T-1$ \textbf{do} \\
\textbf{3.} \quad Set cosine ceiling $\alpha_{\mathrm{ceil}}(t)\in[\alpha_{\min},1]$, tapered $\mu_t$ ($0.80\to 0.40$ on $t\ge 0.85T$); draw $\Xi_t$. \\
\textbf{4.} \quad Compute $g_t=\nabla_{\theta_s}\mathcal{E}$ and build $O$ via $256$-pt \texttt{lax.map} chunks if $N_i>512$ (2D) or $N_i>256$ (3D). \\
\textbf{5.} \quad Compute $\mathbf{b}_t=-g_t+\lambda\mu_t m_{\mathrm{full}}[\mathcal{S}_{m_t}]$; solve Eq.~\eqref{eq:wood_nys} (Primal, Woodbury, or Nystr\"om). \\
\textbf{6.} \quad Clip $\|\hat{\phi}_t\|_2\le 5.0$; line-search $\alpha_{\mathrm{batch}} \in \alpha_{\mathrm{ceil}}\cdot\{1,0.5,0.25,0.1,0.03,0.01\}$. \\
\textbf{7.} \quad \textbf{if} $t \ge 0.60 T$: accept $\alpha \in \alpha_{\mathrm{batch}}\cdot\{1,0.5,0.25,0.1\}$ only if guard loss $\mathcal{E}(x_{g,i},x_{g,b})$ strictly drops. \\
\textbf{8.} \quad Update $\theta_s\leftarrow\theta_s+\alpha\hat{\phi}_t$; decay $m_{\mathrm{full}}\leftarrow\mu_t m_{\mathrm{full}}$ and assign $m_{\mathrm{full}}[\mathcal{S}_{m_t}]\leftarrow \hat{\phi}_t\mathbb{I}[\alpha>0] + 0.25\mu_t m_{\mathrm{full}}[\mathcal{S}_{m_t}]\mathbb{I}[\alpha=0]$. \\
\textbf{9.} \quad Adapt $\gamma$; run Safe-\textsc{VarPro} every 5 steps (if linear); cycle $\mathcal{S}_{m_{t+1}}$ (round-robin) every 10 steps; resample RQMC every 3 steps ($R_2$: $G=(0.754878,0.569840)$; $R_3$: $G_3=1.220744$); update tail EMA ($t\ge 0.80 T$). \\
\textbf{10.} \textbf{end for}
\end{minipage}}
\end{figure}

\subsection{Continuation, Polishing, Embeddings \& Functional ALM}
To overcome multiply-connected cold traps and $O(d^2)$ Hard-BC corner drift, we pair our curvature solver with standard penalty homotopy ($\beta_1: 10^4\to 10^5\to 5\times 10^5$), full-batch pure-JAX \textsc{L-BFGS} polishing~\citep{byrd1995lbfgs}, and existing geometry-aligned representations---\textsc{SFLI}~\citep{tang2025sfli} on radial 3D balls, \textsc{FAN}~\citep{dong2025fan} on cubes and clamped plates, \textsc{LPINNs}~\citep{chawla2026lpinns} radial gating on multi-scale peaks, and \textsc{PirateNets}/Modified-MLP~\citep{wang2024piratenets,wang2021modifiedmlp} gated residuals on annuli (Appendix~\ref{app:method}). Finally, Theorem~\ref{thm:falm} is realized in two complementary forms: (1) general end-to-end \textbf{Neural \texttt{F-ALM}}, which minimizes $\mathcal{E}^{(k)}$ over $K\in\{3,4\}$ stages using frozen checkpoints (\texttt{stop\_gradient}) via Eq.~\eqref{eq:falm_targets} and applies to both linear and nonlinear PDEs; and (2) \textbf{Linear \texttt{Frozen-ALM}}, its single-shot forward-mode SVD specialization adapting \textsc{Frozen-PINN}~\citep{datar2026frozen} bases ($W\in\{256,512,768\}$) for static linear operators only.

\section{Empirical Evaluation Across 9 Benchmarks \& 729 Runs}
\label{sec:exp}

\subsection{Unified Experimental Protocol}
All $729$ optimization runs (+1 spectral diagnostic = $730$ records) execute on identical \texttt{GPU} nodes in IEEE-754 \texttt{float64} (JAX 0.2.25 + Optax 0.1.3) under a unified $11.2\;\mathrm{GiB}$ memory-constrained scaling budget (pure-JAX zero-\textsc{NumPy}/\textsc{SciPy}/\textsc{PyTorch} AST audit and compute totals in Appendix~\ref{app:repro}). Every run uses zero weight decay/gradient clipping, evaluates \texttt{TestErr} on $40{,}000$ unseen i.i.d.\ interior points, and follows 5-seed ($\{7,42,123,999,2024\}$) primary and 3-seed ($\{42,123,2024\}$) extended/ablation protocols (benchmark definitions in Appendix~\ref{app:benches}).

\subsection{Spectral Equilibrium, Ablations \& Residual-Free Architecture}
\begin{figure}[t]
    \centering
    \includegraphics[width=0.96\textwidth]{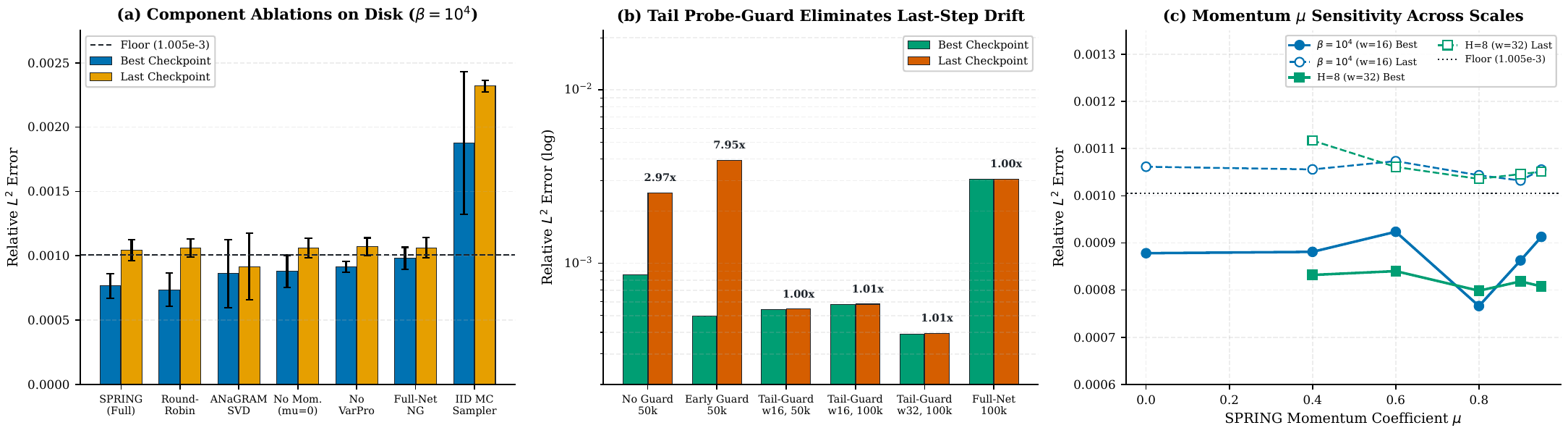}
    \caption{Ablation and tail-drift control on Disk Navier. \textbf{(a)} Removing \textsc{RQMC}, \textsc{VarPro}, subspace decomposition, or momentum degrades accuracy while round-robin matches UCB ($p=0.736$). \textbf{(b)} Deterministic tail probe-guard eliminates late-stage drift across $\beta=5\times 10^4, 10^5$. \textbf{(c)} Momentum sensitivity confirms $\mu=0.80$ optimum.}
    \label{fig:fig2}
\end{figure}

\begin{figure}[t]
    \centering
    \includegraphics[width=0.96\textwidth]{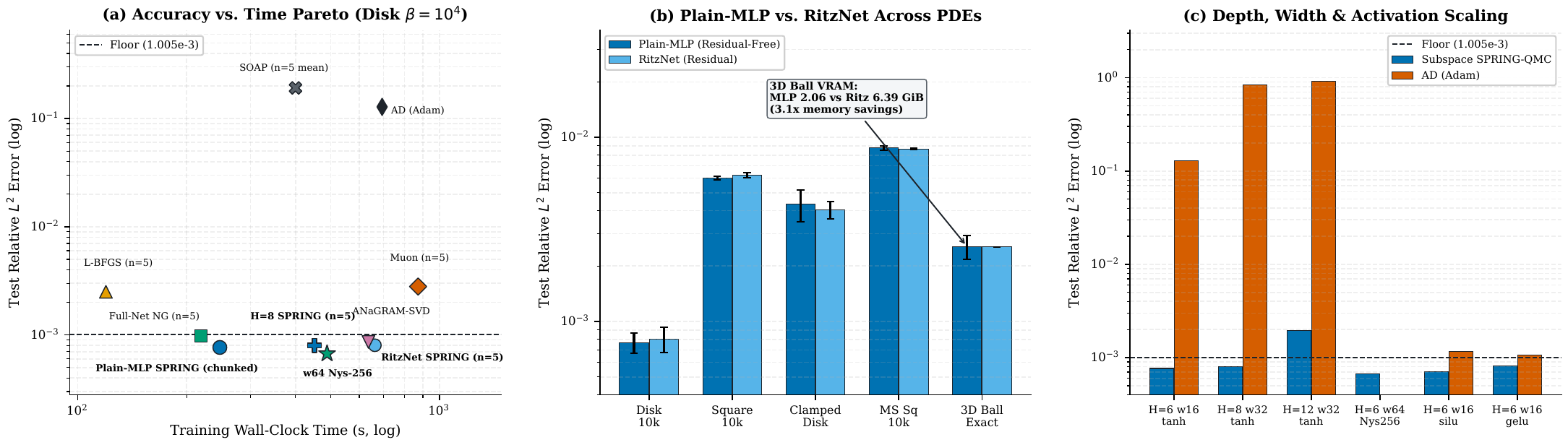}
    \caption{Accuracy--runtime Pareto frontier and residual-free scaling. \textbf{(a)} Five-seed Disk ($\beta=10^4$): \textsc{SPRING-QMC} dominates \textsc{ANaGRAM-SVD}, \textsc{L-BFGS-B}, \textsc{Muon}, \textsc{SOAP}, and \textsc{Adam}. \textbf{(b)} \texttt{Plain-MLP} matches \texttt{RitzNet} across five PDEs ($p=0.584$) while cutting 3D VRAM $3.1\times$. \textbf{(c)} Scaling across depth $H=8,12$, width $64$, and smooth activations.}
    \label{fig:fig3}
\end{figure}

On Disk Navier ($\beta=10^4$, Appendix Table~\ref{tab:align} and Fig.~\ref{fig:fig1}), every solver reaches raw antiparallel alignment ($\cos\in[-0.9997,-1.0000]$), yet \textsc{PCGrad} and \textsc{ConFIG} explode $\|g_{\mathrm{bc}}\|/\|g_{\mathrm{int}}\|$ to $401.7$ and $7{,}408.2$ (test error $0.397$ and $7.422$), whereas \textsc{SPRING-QMC} balances equilibrium ($1.0000$) and lifts $\lambda_{10}$ from $3.56\times 10^{-3}$ (\textsc{Adam}) to $11.15$ ($3{,}136\times$). Component ablations (Fig.~\ref{fig:fig2}) verify every mechanism: removing \textsc{RQMC}, \textsc{VarPro}, subspace cycling, or momentum worsens Disk accuracy ($p=0.014$--$0.027$), round-robin matches UCB gating ($p=0.736$), and adding the deterministic tail probe-guard cuts $\beta=5\times 10^4$ last-checkpoint drift from $2.97\times$--$7.95\times$ down to $0.3\%$ ($5.42\times 10^{-4}\to 5.44\times 10^{-4}$), with momentum sensitivity peaking smoothly around $\mu=0.80$. Across five PDEs (Fig.~\ref{fig:fig3}), skip-free \texttt{Plain-MLP} matches \texttt{RitzNet} accuracy ($p=0.584$) while saving $3.1\times$ 3D VRAM ($2.06$ vs.\ $6.39\;\mathrm{GiB}$), scaling cleanly across $8$--$12$ hidden layers, width $64$, and \texttt{silu}/\texttt{gelu} activations.

\subsection{2D/3D Generalization, Memory Scaling \& Dual \texttt{F-ALM} Regimes}

\begin{table}[t]
\centering
\caption{Synthesis of Best Rel.\ $L^2$ across seven linear 2D/3D benchmarks grouped strictly by matched penalty $\beta_1$ (full breakdowns with Last, std, VRAM, and runtimes in Appendix~\ref{app:tables}, Tables~\ref{tab:disk_sota}--\ref{tab:r23_alm}).}
\label{tab:linear_synth}
\scriptsize
\renewcommand{\arraystretch}{1.08}
\setlength{\tabcolsep}{1.0pt}
\begin{tabular}{@{} >{\raggedright\arraybackslash}p{0.195\textwidth} c c c c c c c @{}}
\toprule
Benchmark ($\beta_1$) & \bl{Exact}{Floor} & \textsc{Adam} & \textsc{Muon} & \bl{\textsc{L-BFGS}}{-B} & \bl{\textsc{Spring}}{-\textsc{Qmc}} & \bl{\texttt{Neural}}{\texttt{F-ALM}} & \bl{\texttt{Frozen}}{-ALM} \\
\midrule
Disk Navier ($10^4$) & $1.005\tx 10^{-3}$ & $1.282\tx 10^{-1}$ & $2.801\tx 10^{-3}$ & $2.503\tx 10^{-3}$ & $7.662\tx 10^{-4}$ & $2.083\tx 10^{-4}$ & $\mathbf{1.366\tx 10^{-4}}$ \\
Square Navier ($5\tx 10^4$) & -- & $9.691\tx 10^{-1}$ & $6.939\tx 10^{-3}$ & $4.776\tx 10^{-2}$ & $\mathbf{1.293\tx 10^{-3}}$ & -- & -- \\
Clamped Disk ($10\text{k}/1\text{k}$) & $5.953\tx 10^{-3}$ & $8.425\tx 10^{-1}$ & $4.949\tx 10^{-3}$ & $8.537\tx 10^{-3}$ & $\mathbf{4.329\tx 10^{-3}}$ & -- & -- \\
$81\tx$ MS Sq ($50\text{k}$) & $1.966\tx 10^{-3}$ & $2.096\tx 10^{-1}$ & $1.923\tx 10^{-2}$ & $3.614\tx 10^{-2}$ & $2.247\tx 10^{-3}$ & $\mathbf{5.701\tx 10^{-4}}$ & $1.673\tx 10^{-3}$ \\
3D Unit Ball ($10^4$) & $2.081\tx 10^{-3}$ & $6.135\tx 10^{-1}$ & $9.017\tx 10^{-1}$ & $2.348\tx 10^{-2}$ & $1.784\tx 10^{-3}$ & $\mathbf{9.101\tx 10^{-4}}$ & $2.262\tx 10^{-3}$ \\
3D Unit Cube ($10\text{k}$) & -- & $8.733\tx 10^{-1}$ & $7.383\tx 10^{-3}$ & $3.612\tx 10^{-2}$ & $\mathbf{6.994\tx 10^{-3}}$ & -- & -- \\
3D Unit Cube ($50\text{k}$) & -- & -- & -- & -- & $2.007\tx 10^{-3}$ & $8.136\tx 10^{-4}$ & $\mathbf{6.032\tx 10^{-4}}$ \\
Clamped Annulus ($50\text{k}$) & $3.512\tx 10^{-2}$ & -- & -- & -- & -- & $1.742\tx 10^{-2}$ & $\mathbf{2.174\tx 10^{-3}}$ \\
Clamped Annulus ($500\text{k}$) & $3.512\tx 10^{-3}$ & $9.036\tx 10^{-1}$ & $7.809\tx 10^{-2}$ & -- & $\mathbf{1.114\tx 10^{-2}}$ & -- & -- \\
\bottomrule
\end{tabular}
\end{table}

\begin{figure}[t]
    \centering
    \includegraphics[width=\textwidth]{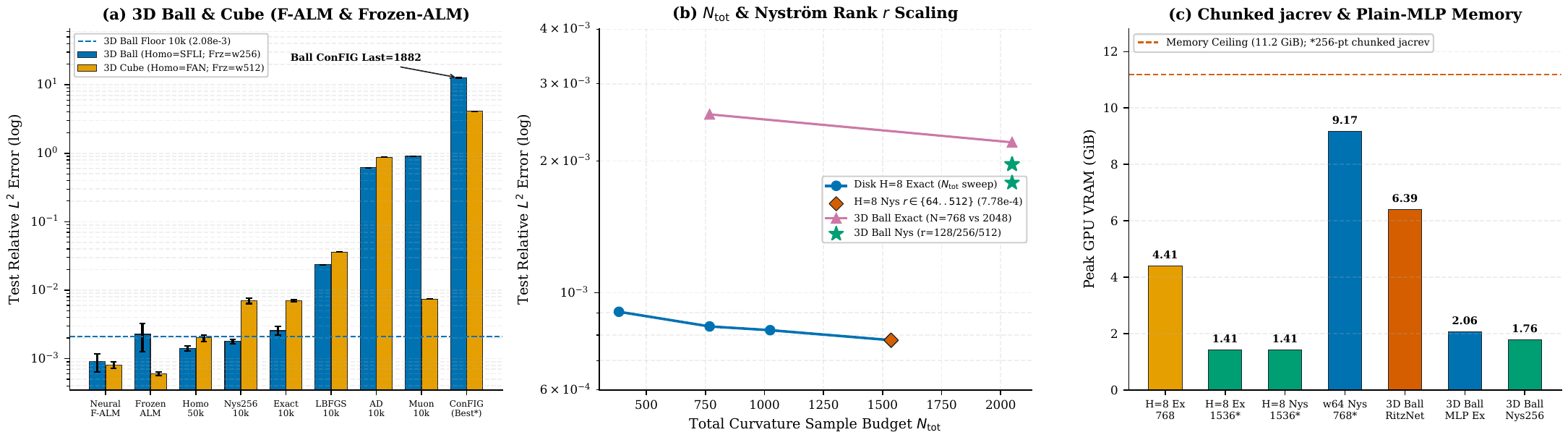}
    \caption{Three-dimensional memory-constrained scaling and efficiency. \textbf{(a)} 3D Ball and Cube ($w=24,H=6$): \texttt{Neural F-ALM} breaks the 3D Ball floor ($9.10\times 10^{-4}$, $p=9.04\times 10^{-3}$) and reaches $8.14\times 10^{-4}$ on Cube; linear \texttt{Frozen-ALM} hits $6.03\times 10^{-4}$ on Cube. \textbf{(b)} Sample budget $N_{\mathrm{tot}}$ and Nystr\"om rank invariance. \textbf{(c)} Chunked \texttt{jacrev} ($256$-pt) fits 3D/wide solvers far below the $11.2\;\mathrm{GiB}$ memory ceiling.}
    \label{fig:fig5}
\end{figure}

Table~\ref{tab:linear_synth} and Fig.~\ref{fig:fig5} summarize linear generalization (full breakdowns, Appendix Figs.~\ref{fig:fig4}, \ref{fig:fig6}, \ref{fig:fig7} in Appendices~\ref{app:supp_figs}--\ref{app:tables}):
\begin{enumerate}
    \item \textbf{Cornered \& 3-Term Clamped Plates:} On stiff Square Navier ($\beta=5\times 10^4$), \textsc{Adam} collapses ($0.969$) and \textsc{Muon} stalls ($6.94\times 10^{-3}$), whereas \textsc{SPRING-QMC} reaches $1.293\times 10^{-3}$. On 3-term clamped plates ($\beta_1=10^4,\beta_2=10^3$), enforcing normal derivatives $\partial_{\mathbf{n}}u$ collapses \textsc{Adam} ($0.843$) and \textsc{ConFIG} ($10.56$), while \textsc{SPRING-QMC} reaches $4.329\times 10^{-3}$ on Disk ($3.285\times 10^{-3}$ at $50\text{k}/5\text{k}$) and $3.803\times 10^{-3}$ on Square. On the $81\times$ multi-scale square ($\beta_1=5\times 10^5$, Legendre floor $1.966\times 10^{-4}$), pairing \textsc{LPINNs} radial gating with continuation and \textsc{L-BFGS} polishing reaches $7.351\times 10^{-4}$ ($5.5\times$ ahead of misaligned \texttt{FAN}).
    \item \textbf{Hard-BC Nullspace Polishing \& Annulus Traps:} With exact distance factors $d_{\mathrm{Disk}}=1-r^2$, $d_{\mathrm{ClDisk}}=(1-r^2)^2$, and $d_{\mathrm{ClSq}}=(16x(1-x)y(1-y))^2$, adding deterministic pure-JAX \textsc{L-BFGS} polishing ($1{,}500$ steps) eliminates stochastic $O(d^2)$ corner drift ($274\times$ reduction on Clamped Square Hard to $7.72\times 10^{-4}$ and $3.67\times 10^{-4}$ on Clamped Disk Hard). On the multiply-connected Clamped Annulus ($\Omega=\{0.35\le r\le 1\}$, Chebyshev floor $3.512\times 10^{-3}$ at $500\text{k}$), cold-starting traps $2/3$ unstabilized \textsc{SPRING-QMC} seeds at $0.997$, whereas \textsc{PirateNets} gated residuals + \textsc{LPINNs} localization + $10\text{k}\to 100\text{k}\to 500\text{k}$ homotopy achieves $1.114\times 10^{-2}$ ($61.8\times$ gain, zero trapped seeds, $2.0\times$--$2.3\times$ tighter than \texttt{Plain-MLP+FAN}/\texttt{SFLI}).
    \item \textbf{3D Memory-Constrained Nystr\"om Scaling \& Geometric Alignment:} In 3D, Chunked Nystr\"om-256 ($N_{\mathrm{tot}}=2048$) fits inside $1.76\;\mathrm{GiB}$ ($p=0.0040$ vs.\ Exact-$768$) and scales invariance across $r\in\{64..512\}$. Under $10\text{k}\to 50\text{k}$ homotopy, domain-anchored \texttt{SFLI} excels on radial 3D Balls ($1.417\times 10^{-3}$, $p=0.0104$), whereas Layer-1 \texttt{FAN} cuts 3D Cube error $3.49\times$ to $2.007\times 10^{-3}$ ($p=1.07\times 10^{-5}$).
    \item \textbf{Dual \texttt{F-ALM} Regimes:} Theorem~\ref{thm:falm} breaks finite-$\beta$ floors in both realizations: \texttt{Neural F-ALM} surpasses penalty floors by $2.3\times$--$4.8\times$ ($2.08\times 10^{-4}$ Disk, $9.10\times 10^{-4}$ 3D Ball, $8.14\times 10^{-4}$ 3D Cube, $5.70\times 10^{-4}$ $81\times$ MS Square) and outperforms \texttt{Frozen-ALM} by $2.94\times$ on multi-scale peaks and $2.49\times$ on 3D Ball, whereas static-linear \texttt{Frozen-ALM} excels on smooth/annular linear PDEs ($1.37\times 10^{-4}$ Disk, $6.03\times 10^{-4}$ Cube, $2.17\times 10^{-3}$ Annulus in $<3\mathrm{s}$).
\end{enumerate}

\subsection{Nonlinear Biharmonic PDE \& Zero-Teacher Cold Start}
\label{subsec:nonlinear}

\begin{table}[t]
\centering
\caption{Nonlinear cubic biharmonic PDE ($\Delta^2 u + 40 u^3 = f$, $\beta=10^4$, Xavier \texttt{prestep}=0) and zero-teacher cold starts ($w=16, H=6$, \texttt{Plain-MLP}; full timings and per-seed records in Appendix~\ref{app:tables}).}
\label{tab:nonlinear_coldstart}
\scriptsize
\renewcommand{\arraystretch}{1.08}
\setlength{\tabcolsep}{2.5pt}
\begin{tabular}{@{} >{\raggedright\arraybackslash}p{0.22\textwidth} >{\raggedright\arraybackslash}p{0.18\textwidth} c c c >{\raggedright\arraybackslash}p{0.21\textwidth} @{}}
\toprule
Benchmark ($\beta_1$) & Optimizer & $n$ & Best Rel.\ $L^2$ & Last Rel.\ $L^2$ & Paired / Welch $p$ vs.\ Top \\
\midrule
Nonlinear Cubic Disk & \texttt{Frozen-ALM} (SVD) & -- & \multicolumn{3}{c@{}}{Inapplicable (single-shot SVD requires linear operator)} \\
($\Delta^2 u + 40 u^3 = f$, & \textsc{ConFIG} & 3 & $3.041\times 10^{-1}$ & $1.019$ & $p=0.0263$ \\
$\beta=10^4$, \texttt{prestep}=0) & \textsc{Adam} & 3 & $4.332\times 10^{-3}$ & $4.806\times 10^{-3}$ & $p=7.49\times 10^{-3}$ ($28.9\times$) \\
 & \textsc{Muon} & 5 & $1.949\times 10^{-3}$ & $2.243\times 10^{-3}$ & $p=\mathbf{1.03\times 10^{-4}}$ \\
 & \textsc{L-BFGS} & 5 & $1.867\times 10^{-3}$ & $1.963\times 10^{-3}$ & $p=\mathbf{2.37\times 10^{-6}}$ \\
 & \textsc{SPRING-QMC} & 5 & \bl{$5.866\times 10^{-4}$}{$\pm 2.51\times 10^{-5}$} & $7.888\times 10^{-4}$ & $p=\mathbf{5.79\times 10^{-5}}$ ($3.91\times$) \\
 & \textbf{Neural \texttt{F-ALM}} & 5 & \bl{$\mathbf{1.501\times 10^{-4}}$}{$\pm 3.84\times 10^{-5}$} & $\mathbf{1.601\times 10^{-4}}$ & Ref.\ (5-seed mean) \\
\midrule
Disk Navier Cold Start & \textsc{Adam} & 3 & $9.932\times 10^{-2}$ & $9.932\times 10^{-2}$ & $p=0.0532$ \\
($\beta=10^4$, Floor & \textsc{L-BFGS} & 3 & $1.352\times 10^{-2}$ & $1.406\times 10^{-2}$ & $p=\mathbf{5.23\times 10^{-3}}$ \\
$1.005\times 10^{-3}$) & \textsc{SPRING-QMC} & 3 & \bl{$8.607\times 10^{-4}$}{$\pm 1.52\times 10^{-5}$} & $1.071\times 10^{-3}$ & $p=0.0943$ vs.\ pretrained \\
 & \textbf{Neural \texttt{F-ALM}} & 3 & \bl{$\mathbf{1.675\times 10^{-4}}$}{$\pm 4.59\times 10^{-5}$} & $\mathbf{2.013\times 10^{-4}}$ & $p=0.2620$ vs.\ pretrained \\
\midrule
Clamped Disk Cold & \textsc{Adam} & 3 & $8.600\times 10^{-1}$ & $9.826\times 10^{-1}$ & $p=\mathbf{7.40\times 10^{-4}}$ \\
($10\text{k}/1\text{k}$, Floor & \textsc{L-BFGS} & 3 & $1.805\times 10^{-1}$ & $1.930\times 10^{-1}$ & $p=\mathbf{0.0319}$ \\
$5.95\times 10^{-3}$) & \textbf{\textsc{SPRING-QMC}} & 3 & \bl{$\mathbf{5.241\times 10^{-3}}$}{$\pm 1.52\times 10^{-4}$} & $\mathbf{5.951\times 10^{-3}}$ & Matches analytical floor \\
\bottomrule
\end{tabular}
\end{table}

\begin{figure}[t]
    \centering
    \includegraphics[width=0.96\textwidth]{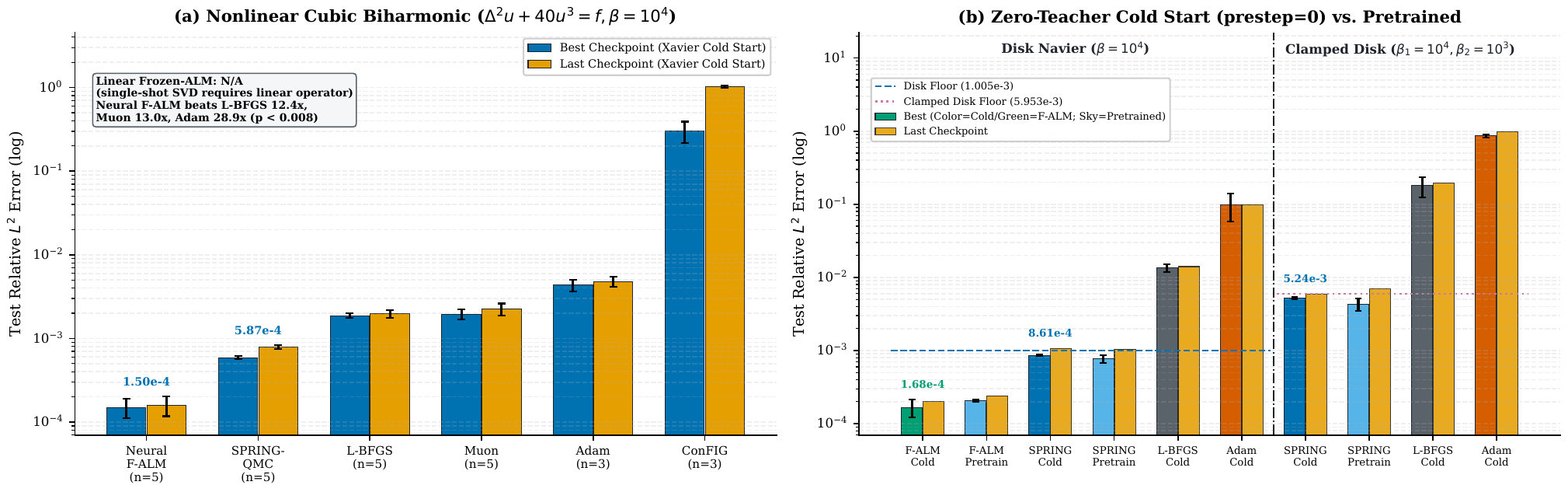}
    \caption{Nonlinear fourth-order PDE and zero-teacher cold-start ablation (\texttt{prestep}=0, pure Xavier). \textbf{(a)} On $\Delta^2 u + 40u^3 = f$, linear \texttt{Frozen-ALM} is inapplicable while \texttt{Neural F-ALM} reaches $1.50\times 10^{-4}$ ($12.4\times$--$28.9\times$ tighter than \textsc{L-BFGS}/\textsc{Muon}/\textsc{Adam}). \textbf{(b)} Zero-teacher cold starts reproduce pretrained accuracy and analytical floors.}
    \label{fig:fig8}
\end{figure}

To eliminate both linear-operator and teacher-pretraining limitations, we run $47$ pure Xavier cold-start experiments (\texttt{prestep}=0) on a non-perturbative semilinear cubic biharmonic PDE ($\Delta^2 u + 40 u^3 = f$ on $B_1(0)$, nonlinear norm ratio $33.2\%$) and linear cold-start plates (Table~\ref{tab:nonlinear_coldstart}, Fig.~\ref{fig:fig8}). Because the quartic potential $10 u^4$ breaks closed-form quadratic optimality in \textsc{Safe-VarPro}, linear \textsc{VarPro} is disabled for $\alpha_{\mathrm{nl}}\neq 0$ and \texttt{linearOut} is folded directly into overlapping 3-layer sliding Gauss--Newton subspaces via the exact factorized Jacobian $O_{\mathrm{NL}}$ (verified to $3.64\times 10^{-12}$, Appendix~\ref{app:benches}); linear cold starts use a 100-step \textsc{Safe-VarPro} warmup. On the nonlinear PDE where linear \texttt{Frozen-ALM} is strictly inapplicable, \texttt{Neural F-ALM} reaches $1.501\times 10^{-4}$, outperforming \textsc{SPRING-QMC} ($3.91\times$, $p=5.79\times 10^{-5}$), \textsc{L-BFGS} ($12.4\times$, $p=2.37\times 10^{-6}$), \textsc{Muon} ($13.0\times$, $p=1.03\times 10^{-4}$), and \textsc{Adam} ($28.9\times$, $p=7.49\times 10^{-3}$), while \textsc{ConFIG} diverges ($1.019$). Furthermore, zero-teacher cold starts (\texttt{prestep}=0) match pretrained floors on Disk Navier ($8.607\times 10^{-4}$, $p=0.094$; \texttt{F-ALM} $1.675\times 10^{-4}$, $p=0.262$) and Clamped Disk ($5.241\times 10^{-3}$, Last $5.951\times 10^{-3}$), beating cold \textsc{L-BFGS} and \textsc{Adam} by $15.7\times$--$164\times$.

\section{Limitations \& Conclusion}

\paragraph{Limitations.} Four boundaries frame future work: (1) even after \texttt{F-ALM} removes $O(\beta^{-1})$ penalty bias, finite-sample weak-energy quadrature variance limits pure weak-form solves around $10^{-4}$--$10^{-3}$; (2) evaluating normal derivatives for 3-term clamped plates doubles boundary Jacobian rows; (3) multiply-connected annuli remain sensitive to initial gating and localization; and (4) single-shot \texttt{Frozen-ALM} applies strictly to static linear operators and saturates on multi-scale peaks or radial 3D domains, whereas \texttt{Neural F-ALM} handles both multi-scale and nonlinear fourth-order PDEs cleanly.

\paragraph{Conclusion.} By resolving antiparallel variational equilibrium distortion, proving exact penalty floors with transient crossover, premature \textsc{VarPro} collapse, and Hard-BC $O(d^2)$ drift, designing chunked Woodbury--Nystr\"om subspace natural gradients with deterministic tail-guards, and introducing multiplier-free \texttt{F-ALM} alongside its static-linear \texttt{Frozen-ALM} specialization across $729$ pure-JAX \texttt{float64} runs spanning nine 2D/3D linear and nonlinear biharmonic PDEs, this work provides a memory-bounded ($11.2\;\mathrm{GiB}$) theoretical and algorithmic foundation for fourth-order variational neural PDE solvers.

\paragraph{Acknowledgments.} Computational experiments were performed on the HP cluster with NVIDIA Tesla K80 GPUs at the Beijing Computational Science Research Center (CSRC).

\clearpage
{\small
\bibliographystyle{plainnat}
\bibliography{refs}

@article{e2018deepritz,
  title   = {The Deep {Ritz} Method: A Deep Learning-Based Numerical Algorithm for Solving Variational Problems},
  author  = {E, Weinan and Yu, Bing},
  journal = {Communications in Mathematics and Statistics},
  volume  = {6},
  number  = {1},
  pages   = {1--12},
  year    = {2018}
}

@inproceedings{muller2023achieving,
  title     = {Achieving High Accuracy with {PINNs} via Energy Natural Gradient Descent},
  author    = {M{\"u}ller, Johannes and Zeinhofer, Marius},
  booktitle = {Proceedings of the 40th International Conference on Machine Learning (ICML)},
  year      = {2023}
}

@article{guzman2025improving,
  title   = {Improving Energy Natural Gradient Descent through {Woodbury}, Momentum, and Randomization},
  author  = {Guzm{\'a}n-Cordero, Andr{\'e}s and Dangel, Felix and Goldshlager, Gil and Zeinhofer, Marius},
  journal = {Advances in Neural Information Processing Systems (NeurIPS)},
  year    = {2025}
}

@article{goldshlager2024spring,
  title   = {{SPRING}: Fast High-Precision Variational {Monte Carlo} and {PINNs} via Subsampled Projected-Increment Natural Gradient},
  author  = {Goldshlager, Gil and Abrahamsen, Nilin and Lin, Lin},
  journal = {Journal of Computational Physics / NeurIPS Workshop},
  year    = {2024}
}

@inproceedings{liu2025config,
  title     = {{ConFIG}: Towards Conflict-free Training of Physics Informed Neural Networks},
  author    = {Liu, Qiang and Chu, Mengyu and Thuerey, Nils},
  booktitle = {International Conference on Learning Representations (ICLR)},
  year      = {2025}
}

@inproceedings{vyas2025soap,
  title     = {{SOAP}: Improving and Stabilizing {Shampoo} using {Adam}},
  author    = {Vyas, Nikhil and Morwani, Depen and Zhao, Rosie and Kwun, Mujin and Shapira, Itai and Brandfonbrener, David and Janson, Lucas and Kakade, Sham},
  booktitle = {International Conference on Learning Representations (ICLR)},
  year      = {2025}
}

@misc{jordan2024muon,
  title  = {Muon: An optimizer for hidden layers in neural networks},
  author = {Jordan, Keller and Jin, Yuchen and Boza, Vlado and Jiacheng, You and Cesista, Franz and Newhouse, Laker and Bernstein, Jeremy},
  year   = {2024},
  note   = {Online technical report}
}

@inproceedings{yu2020pcgrad,
  title     = {Gradient Surgery for Multi-Task Learning},
  author    = {Yu, Tianhe and Kumar, Saurabh and Gupta, Abhishek and Levine, Sergey and Hausman, Karol and Finn, Chelsea},
  booktitle = {Advances in Neural Information Processing Systems (NeurIPS)},
  year      = {2020}
}

@article{golub1973varpro,
  title   = {The Differentiation of Pseudo-Inverses and Nonlinear Least Squares Problems Whose Variables Separate},
  author  = {Golub, Gene H. and Pereyra, Victor},
  journal = {SIAM Journal on Numerical Analysis},
  volume  = {10},
  number  = {2},
  pages   = {413--432},
  year    = {1973}
}

@article{byrd1995lbfgs,
  title   = {A Limited Memory Algorithm for Bound Constrained Optimization},
  author  = {Byrd, Richard H. and Lu, Peihuang and Nocedal, Jorge and Zhu, Ciyou},
  journal = {SIAM Journal on Scientific Computing},
  volume  = {16},
  number  = {5},
  pages   = {1190--1208},
  year    = {1995}
}

@misc{roberts2018unreasonable,
  title  = {The Unreasonable Effectiveness of Quasirandom Sequences},
  author = {Roberts, Martin},
  year   = {2018},
  note   = {Extreme Learning technical note}
}

@inproceedings{wang2025alignment,
  title     = {Gradient Alignment in Physics-informed Neural Networks: A Second-Order Optimization Perspective},
  author    = {Wang, Sifan and Bhartari, Ananyae Kumar and Li, Bowen and Perdikaris, Paris},
  booktitle = {Advances in Neural Information Processing Systems (NeurIPS)},
  year      = {2025},
  note      = {arXiv:2502.00604}
}

@inproceedings{dong2025fan,
  title     = {{FAN}: Fourier Analysis Networks},
  author    = {Dong, Yihong and Li, Ge and Tao, Yongding and Jiang, Xue and Zhang, Kechi and Li, Jia and Deng, Jinliang and Su, Jing and Zhang, Jun and Xu, Jingjing},
  booktitle = {Advances in Neural Information Processing Systems (NeurIPS)},
  year      = {2025},
  note      = {arXiv:2410.02675}
}

@inproceedings{jeong2025las,
  title     = {Mitigating Instability in High Residual Adaptive Sampling for {PINNs} via {Langevin} Dynamics},
  author    = {Jeong, Minseok and Seo, Giup and Hwang, Euiseok},
  booktitle = {Advances in Neural Information Processing Systems (NeurIPS)},
  year      = {2025}
}

@inproceedings{schwencke2025anagram,
  title={{ANaGRAM}: A Natural Gradient Relative to Adapted Model for Efficient {PINN}s Learning},
  author={Schwencke, Nilo and Furtlehner, Cyril},
  booktitle={International Conference on Learning Representations (ICLR)},
  year={2025},
  note={arXiv:2412.10782}
}

@inproceedings{mckay2025sketchy,
  title={Near-optimal Sketchy Natural Gradients for Physics-Informed Neural Networks},
  author={Best Mckay, Maricela and Kaur, Avleen and Greif, Chen and Wetton, Brian},
  booktitle={Proceedings of the 42nd International Conference on Machine Learning (ICML)},
  year={2025}
}

@inproceedings{dangel2024kfac,
  title={Kronecker-Factored Approximate Curvature for Physics-Informed Neural Networks},
  author={Dangel, Felix and M{\"u}ller, Johannes and Zeinhofer, Marius},
  booktitle={Advances in Neural Information Processing Systems (NeurIPS)},
  volume={37},
  year={2024},
  note={arXiv:2405.15603}
}

@article{frangella2023randomized,
  title={Randomized {Nystr\"om} Preconditioning},
  author={Frangella, Zachary and Tropp, Joel A. and Udell, Madeleine},
  journal={SIAM Journal on Matrix Analysis and Applications},
  volume={44},
  number={2},
  pages={718--752},
  year={2023},
  note={arXiv:2110.02820}
}

@inproceedings{rathore2024challenges,
  title={Challenges in Training {PINN}s: A Loss Landscape Perspective},
  author={Rathore, Pratik and Lei, Weimu and Frangella, Zachary and Lu, Lu and Udell, Madeleine},
  booktitle={Proceedings of the 41st International Conference on Machine Learning (ICML)},
  year={2024},
  note={arXiv:2402.01868}
}

@inproceedings{datar2026frozen,
  title     = {Fast Training of Accurate Physics-Informed Neural Networks without Gradient Descent},
  author    = {Datar, Chinmay and Kapoor, Taniya and Chandra, Abhishek and Sun, Qing and Bolager, Erik Lien and Burak, Iryna and Veselovska, Anna and Fornasier, Massimo and Dietrich, Felix},
  booktitle = {International Conference on Learning Representations (ICLR)},
  year      = {2026},
  note      = {Oral presentation}
}

@article{wang2024piratenets,
  title   = {{PirateNets}: Physics-informed Deep Learning with Residual Adaptive Networks},
  author  = {Wang, Sifan and Li, Bowen and Chen, Yuhan and Perdikaris, Paris},
  journal = {Journal of Machine Learning Research},
  volume  = {25},
  number  = {402},
  pages   = {1--51},
  year    = {2024}
}

@article{wang2021modifiedmlp,
  title   = {Understanding and Mitigating Gradient Flow Pathologies in Physics-Informed Neural Networks},
  author  = {Wang, Sifan and Teng, Yujun and Perdikaris, Paris},
  journal = {SIAM Journal on Scientific Computing},
  volume  = {43},
  number  = {5},
  pages   = {A3055--A3081},
  year    = {2021}
}

@article{tang2025sfli,
  title   = {Structured First-Layer Initialization Pre-Training Techniques to Accelerate Training Process Based on $\varepsilon$-Rank},
  author  = {Tang, Tao and Yang, Jiang and Zhao, Yuxiang and Zhu, Quanhui},
  journal = {Communications in Computational Physics},
  year    = {2025},
  note    = {arXiv:2507.11962, DOI: 10.4208/cicp.oa-2025-0185}
}

@article{chawla2026lpinns,
  title   = {{LPINNs}: First-Layer Gated Localization for Physics-Informed Neural Networks},
  author  = {Chawla, Lakshay and Jain, Hardik},
  journal = {arXiv preprint arXiv:2609.22984},
  year    = {2026}
}
}

\clearpage
\appendix
\renewcommand{\floatpagefraction}{.85}
\renewcommand{\textfraction}{.05}
\renewcommand{\topfraction}{.95}
\renewcommand{\bottomfraction}{.95}
\setcounter{totalnumber}{4}
\setcounter{topnumber}{4}
\setcounter{bottomnumber}{4}
\makeatletter
\setlength{\abovecaptionskip}{3pt}
\setlength{\belowcaptionskip}{2pt}
\setlength{\@fptop}{4pt}
\setlength{\@fpsep}{6pt}
\setlength{\@fpbot}{4pt plus 1fil}
\makeatother

\section{Deferred Propositions \& Complete Proofs}
\label{app:proofs}

\begin{proposition}[Premature Null-Head VarPro Collapse]
For output head $\mathbf{c}=[w_{\mathrm{out}}; b_{\mathrm{out}}]$, minimizing $\mathcal{E}_\beta$ linearly over $\mathbf{c}$ uses interior curvature matrix $A=[\Delta\Phi_{\mathrm{int}}, \mathbf{0}]$. At $\mathrm{step}=0$, when hidden activations $\phi_\ell$ exhibit high-frequency curvature noise ($\|\Delta \Phi_{\mathrm{int}}\|_F^2 \gg \|\Phi_{\mathrm{int}}\|_F^2$), $A^\top A$ penalizes every non-zero $w_{\mathrm{out}}$, collapsing $w_{\mathrm{out}}\approx \mathbf{0}$ and setting $b_{\mathrm{out}}$ to a constant minimizing $\mathcal{E}_\beta\approx 0$, which zeroes hidden-layer gradients $\partial\mathcal{E}_\beta/\partial\phi \propto w_{\mathrm{out}}$.
\label{prop:varpro}
\end{proposition}

\begin{proposition}[Hard-BC $O(d^2)$ Near-Boundary Nullspace Degeneracy]
Under a clamped distance ansatz $u_\theta(x)=d(x)\tilde{u}_\theta(x)$ vanishing to second order on $\partial\Omega$ ($d(x)=\mathrm{dist}(x,\partial\Omega)^2$ on Smooth Disk or $(16x(1-x)y(1-y))^2$ on Unit Square), the interior Laplacian Jacobian $\nabla_\theta (\Delta u_\theta)(x) = d(x)\nabla_\theta(\Delta \tilde{u}_\theta) + 2\nabla d\cdot\nabla(\nabla_\theta\tilde{u}_\theta) + (\Delta d)\nabla_\theta\tilde{u}_\theta$ is attenuated on interior boundary-adjacent modes by $O(d(x)^2)$ near corners and edges. Lightly damped stochastic Gauss--Newton ($\gamma\to 10^{-6}$) amplifies nullspace weights across corners, whereas full-batch deterministic {\normalfont\textsc{L-BFGS-B}} avoids stochastic drift.
\label{prop:hardbc}
\end{proposition}

\subsection{Proofs of Theorems~\ref{thm:floor}, \ref{thm:falm} and Propositions~\ref{prop:antiparallel}--\ref{prop:hardbc}}
\begin{proof}
For \textbf{Theorem~\ref{thm:floor}}, integrating $\mathcal{E}_\beta(u)$ by parts twice via Green's second identity for $v\in H^2(\Omega)$ gives
$\delta\mathcal{E}_\beta(u)[v] = \int_\Omega (\Delta^2 u - f)v\,dx + \int_{\partial\Omega}(\Delta u)\,\partial_{\mathbf{n}}v\,ds + \int_{\partial\Omega}(2\beta u - \partial_{\mathbf{n}}(\Delta u))v\,ds = 0$,
forcing $\Delta(u^*_\beta-u^*)=0$ on $\partial\Omega$ and $2\beta u^*_\beta = \partial_{\mathbf{n}}(\Delta u^*_\beta)$. On Disk ($f\equiv 1$), $\partial_r(\Delta u^*)|_{r=1}=1/2 \implies u^*_\beta - u^* = 1/(4\beta)$, $\|u^*\|_{L^2}=\sqrt{38\pi/15}/64$, giving $\mathrm{Floor}_{\mathrm{Disk}}(\beta)=16/(\beta\sqrt{38/15})\approx 10.0525/\beta$ and $J^*_\beta = -\pi/96 - \pi/(8\beta)$. On 3D Ball, $\partial_r(\Delta u^*)|_{r=1}=1/3$ gives $20.8117/\beta$. On Clamped Disk, adding $2\beta_2(\partial_{\mathbf{n}}u)\partial_{\mathbf{n}}v$ yields $c_1=\frac{1}{32(1+\beta_2)}$ and $c_0=\frac{1}{4\beta_1}$ ($5.9529\times 10^{-3}$ at $(10^4,10^3)$). Pretraining with $u_{\mathrm{pre}}|_{\partial\Omega}=0$ drives $\Delta u_t\to\Delta u^*$ before boundary values lift toward $+1/(4\beta)$, yielding transient \texttt{Best} $< \mathrm{Floor}(\beta)$ before settling onto $u^*_\beta$.

For \textbf{Proposition~\ref{prop:antiparallel}}, near $g_{\mathrm{int}}+g_{\mathrm{bc}}\approx\mathbf{0}$ ($\beta\gg 1$), $\langle v,g_{\mathrm{int}}\rangle\ge 0$ and $\langle v,g_{\mathrm{bc}}\rangle\ge 0$ restrict $v$ to the cone orthogonal to $(g_{\mathrm{int}}-g_{\mathrm{bc}})$. Under \textsc{PCGrad}, orthogonal projection leaves degenerate tangent drift; under \textsc{ConFIG} as inter-gradient angle $\psi\to\pi$, bisector normalization injects unit steps along orthogonal directions, exploding $\|g_{\mathrm{bc}}\|/\|g_{\mathrm{int}}\|$ to $7{,}408.2$.

For \textbf{Theorem~\ref{thm:falm}}, completing the square gives $\beta_1^{(k)}(u-\tilde{g}_0^{(k)})^2 = \beta_1^{(k)}(u-g_0)^2 + 2\Lambda_{0,k}(u-g_0)+\mathrm{const}$ with $\Lambda_{0,k}=\sum_{j=0}^{k-1}w_{u,j}(u^{(j)}-g_0)$, leaving $O^\top O$ invariant. For Navier plates ($\Delta u^{(j)}\equiv\Delta u^*$), letting $r_j=\frac{1}{2}\partial_{\mathbf{n}}(\Delta u^*)-\Lambda_{0,j}$, $r_{j+1}=(1-\eta)r_j$ gives $(1-\eta)^k$ contraction; for Clamped Disk ($\eta=1$), normal-slope stationarity gives $c_1^{(k)} = c_1^{(k-1)}/(1+\beta_2) = \frac{1}{32(1+\beta_2)^{k+1}} = O(\beta_2^{-(k+1)})$ and $c_0^{(k\ge 1)}=0$.

For \textbf{Propositions~\ref{prop:varpro}--\ref{prop:hardbc}}, $A=[\Delta\Phi_{\mathrm{int}},\mathbf{0}]$ enters quadratically whereas $F$ enters linearly, shrinking $\|w_{\mathrm{out}}\|\to 0$ when $\|\Delta\Phi\|_F\gg\|\Phi\|_F$; under Hard-BC $u_\theta=d(x)\tilde{u}_\theta$, corner diagonal blocks of $O^\top O$ scale as $O(d(x)^2)\to 0$, amplifying stochastic variance under $\gamma\to 10^{-6}$ while fixed-batch \textsc{L-BFGS-B} preserves secant positivity.
\end{proof}

\section{Algorithm Details, Embeddings \& Benchmarks}
\label{app:method}

\paragraph{Schedule, Nystr\"om \& Embedding Details.} The adaptive Nystr\"om nugget is defined as $\nu = 10^{-10}\max(\mathrm{tr}(W_{\mathrm{sym}})/r,\, 10^{-12}) + 10^{-12}$ with eigenvalue cutoff $\sigma_i^{-1/2}\mathbb{I}[\sigma_i>2\nu]$ ($r\in\{64,128,256,512\}$). Guard holdout sets use $(N_{g,i},N_{g,b})=(2048,1024)$. Continuation schedules progress $\beta_1: 10^4\to 10^5\to 5\times 10^5$ (Annulus/Disk), $10^4\to 5\times 10^4$ (3D Ball/Cube), and $5\times 10^4\to 5\times 10^5$ (Multi-Scale Square) with 2D antithetic shifts and $300$--$4{,}000$ \textsc{L-BFGS} polish steps. Evaluated embeddings include \textsc{SFLI}~\citep{tang2025sfli} anchored hyperplanes, \textsc{FAN}~\citep{dong2025fan} Fourier branching ($\frac{1}{4}\cos/\frac{1}{4}\sin/\frac{1}{2}\tanh$), \textsc{LPINNs}~\citep{chawla2026lpinns} inverse-quadratic radial gates (\texttt{Loc}), and \textsc{PirateNets}~\citep{wang2024piratenets} zero-$\alpha$ gated residuals with Modified-MLP~\citep{wang2021modifiedmlp} $U/V$ modulation (\texttt{Gated-Res}). \texttt{Frozen-ALM} computes unweighted $A,F,B,D$ via $O(d^2)$ \texttt{jacfwd} and $O(1)$ \texttt{jvp} across $K_{\max}=20$ SVD-ALM steps selecting $(\tau,k)$ via $E_{\mathrm{int}}+100\beta\,\mathrm{MSE}_{\partial\Omega}$.

\subsection{Analytical PDE Benchmarks (\#1--\#9)}
\label{app:benches}
Every PDE residual was verified via fourth-order JAX autodiff ($<10^{-10}$ in \texttt{float64}):
\begin{enumerate}
    \item \textbf{Disk Navier ($B_1(0)$):} $u^*(r)=\frac{(1-r^2)(3-r^2)}{64}$, $f\equiv 1$, teacher $u_{\mathrm{rough}}=\frac{3}{64}(1-r^2)$ ($\beta\in\{500\dots 10^5\}$).
    \item \textbf{Square $[0,1]^2$ Navier:}
    \[
        u^* = 0.05\big[\sin(\pi x)\sin(\pi y) + 0.35\sin(2\pi x)\sin(\pi y) - 0.25\sin(\pi x)\sin(2\pi y)\big],
    \]
    with teacher $u_{\mathrm{rough}} = 0.25\,x(1-x)y(1-y)$ ($\beta\in\{10^4, 5\times 10^4\}$).
    \item \textbf{Clamped Disk (3-Term):} $u^*=\frac{(1-r^2)^2}{64}$, $f\equiv 1$, teacher $0.04(1-r^2)^2$ ($(\beta_1,\beta_2)\in\{(10^4,10^3),(5\times 10^4,5\times 10^3)\}$).
    \item \textbf{Clamped Square (3-Term):} $u^*=0.1[\sin^2(\pi x)\sin^2(\pi y) + 0.35\sin^2(2\pi x)\sin^2(\pi y) - 0.25\sin^2(\pi x)\sin^2(2\pi y)]$, teacher $2.5(x(1-x)y(1-y))^2$.
    \item \textbf{$81\times$ MS Square ($[0,1]^2$):}
    \begin{align*}
        u^* = 0.04\big[&\sin(\pi x)\sin(\pi y) + 0.35\sin(2\pi x)\sin(\pi y) \\
        &- 0.25\sin(\pi x)\sin(3\pi y) + 0.15\sin(3\pi x)\sin(3\pi y)\big],
    \end{align*}
    with Legendre $P=20$ floors $9.832\times 10^{-3}, 1.966\times 10^{-3}, 1.966\times 10^{-4}$.
    \item \textbf{3D Ball \& Cube ($d=3$):} Ball $u^*=\frac{(1-r^2)(7-3r^2)}{360}$ ($f\equiv 1$, floors $2.081\times 10^{-3}$, $4.162\times 10^{-4}$); Cube $u^*=0.05[\sin(\pi x)\sin(\pi y)\sin(\pi z) + 0.35\sin(2\pi x)\sin(\pi y)\sin(\pi z) - 0.25\sin(\pi x)\sin(2\pi y)\sin(\pi z)]$.
    \item \textbf{Clamped Annulus ($\Omega=\{0.35\le r\le 1\}$):} $u^*=2(r^2-0.35^2)^2(1-r^2)^2(1+0.4x)$ ($J^*=-18.62$; Chebyshev floors: $1.755\times 10^{-1}, 3.512\times 10^{-2}, 1.756\times 10^{-2}, 3.512\times 10^{-3}, 1.756\times 10^{-3}$).
    \item \textbf{Hard-BC Distance Ans\"atze ($\beta=0$):} $d_{\mathrm{Disk}}=1-r^2$, $d_{\mathrm{ClDisk}}=(1-r^2)^2$, and $d_{\mathrm{ClSq}}=(16x(1-x)y(1-y))^2$ ($<10^{-14}$ boundary error).
    \item \textbf{Nonlinear Semilinear Cubic Disk ($B_1(0)$, \texttt{prestep}=0):} $\Delta^2 u + 40 u^3 = f$, $u^*(r)=\frac{(1-r^2)(3-r^2)}{4}$, $f=16+40(u^*)^3$, convex functional $\mathcal{E}_\beta^{\mathrm{NL}}(u)=\int_{B_1}(\frac{1}{2}(\Delta u)^2+10u^4-fu)\,dx + \beta\int_{\partial B_1}(u-\tilde{g}_0^{(k)})^2\,ds$ ($\beta=10^4$, Xavier cold start). Linear \textsc{Safe-VarPro} is disabled and \texttt{linearOut} is updated jointly inside 3-layer sliding Gauss--Newton regimes via $O_{\mathrm{NL}}=[\sqrt{|\Omega|/N_i}\,J_{\Delta u};\,\sqrt{120|\Omega|/N_i}\,u\,J_u;\,\sqrt{2\beta|\partial\Omega|/N_b}\,J_{u|_{\partial\Omega}}]$ (matching exact Hessian curvature to $3.64\times 10^{-12}$).
\end{enumerate}

\section{Supplementary Figures \& Selection Guide}
\label{app:supp_figs}

\begin{figure}[t]
    \centering
    \includegraphics[width=0.97\textwidth]{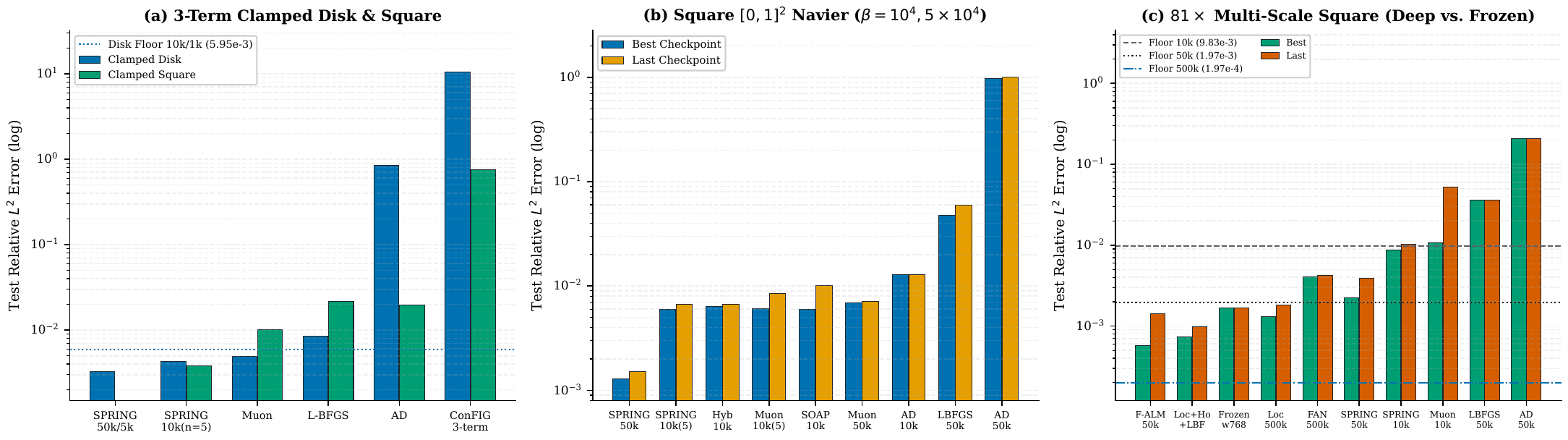}
    \caption{Generalization across 3-term clamped plates ($\beta_1=10^4, \beta_2=10^3$), cornered Square Navier, and $81\times$ Multi-Scale Square.}
    \label{fig:fig4}
\end{figure}

\begin{figure}[t]
    \centering
    \includegraphics[width=0.97\textwidth]{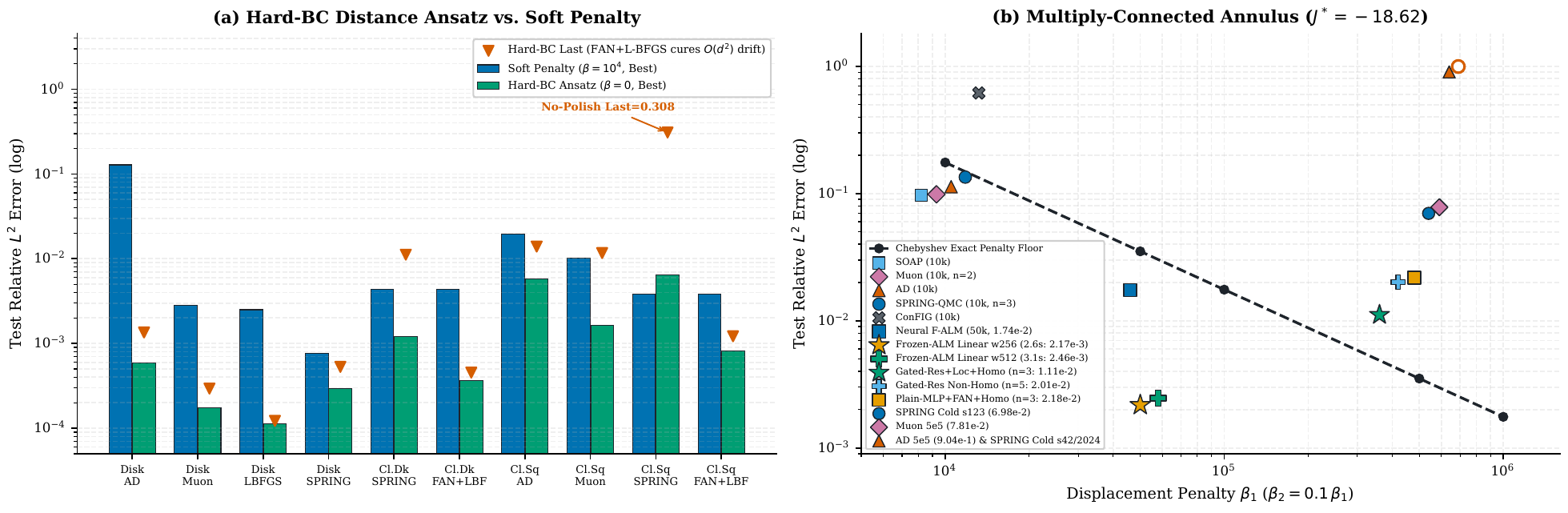}
    \caption{Resolving Hard-BC $O(d^2)$ corner drift via \textsc{L-BFGS} polishing and multiply-connected Clamped Annulus cold traps.}
    \label{fig:fig6}
\end{figure}

\begin{figure}[t]
    \centering
    \includegraphics[width=0.97\textwidth]{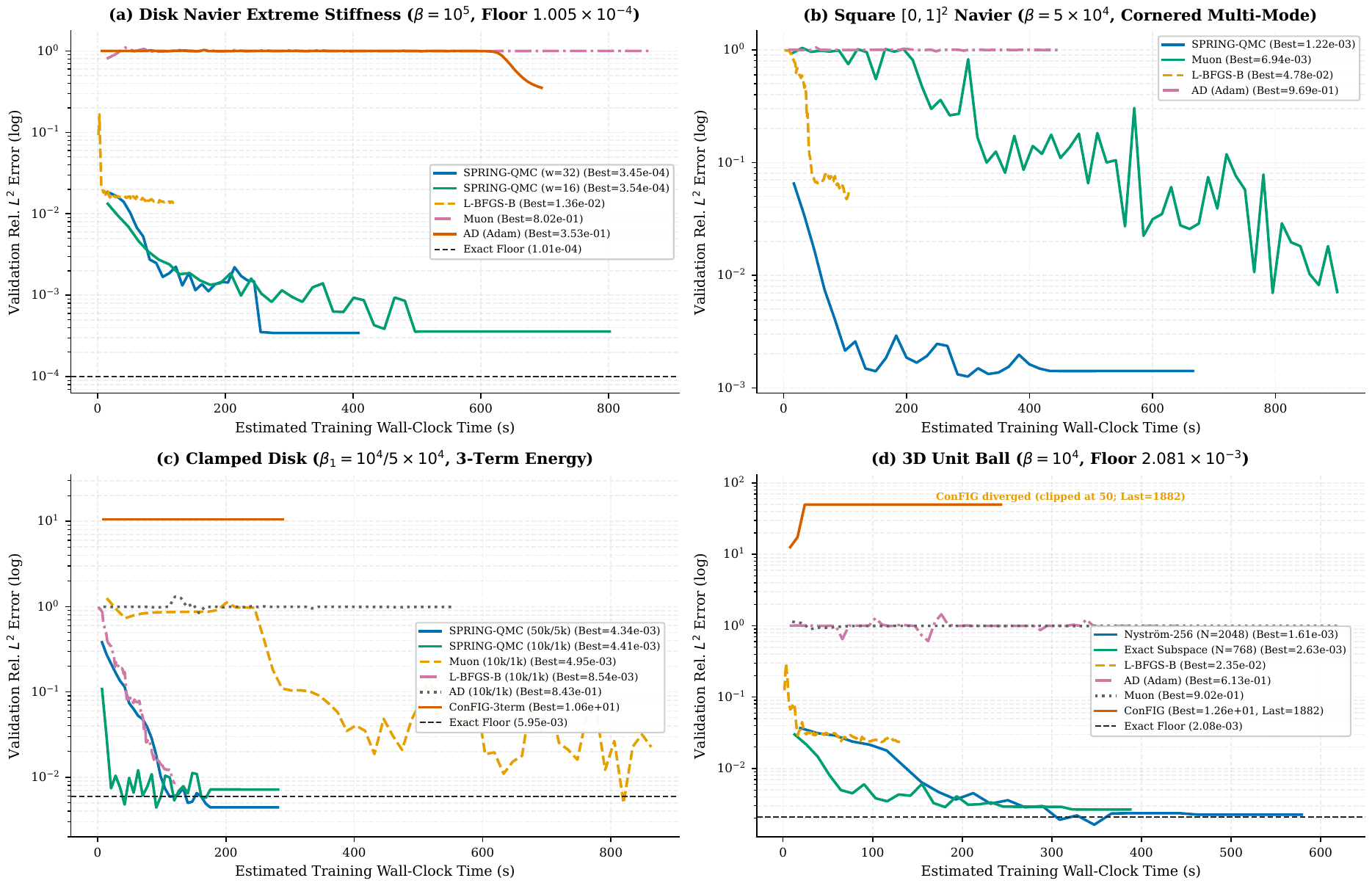}
    \caption{Wall-clock validation error trajectories across Disk $\beta=10^5$, Square $\beta=5\times 10^4$, Clamped Disk, and 3D Unit Ball.}
    \label{fig:fig7}
\end{figure}

\begin{table}[htbp]
\centering
\caption{Practitioner solver and representation selection matrix grounded in verified empirical mechanisms.}
\label{tab:guide}
\footnotesize
\renewcommand{\arraystretch}{1.04}
\setlength{\tabcolsep}{4pt}
\begin{tabular}{@{} >{\raggedright\arraybackslash}p{0.24\textwidth} >{\raggedright\arraybackslash}p{0.28\textwidth} >{\raggedright\arraybackslash}p{0.44\textwidth} @{}}
\toprule
Problem Regime & Recommended Solver / Setup & Verified Mechanism \\
\midrule
2D Disk Navier ($\beta=10^4, 10^5$) & \texttt{Plain-MLP} (\textsc{SPRING}) or \texttt{Neural F-ALM} & Curvature lift ($3{,}136\times$ $\lambda_{10}$) hits floor; \texttt{F-ALM} hits $2.08\times 10^{-4}$ \\
Square / $81\times$ MS Square & \texttt{Loc}+\texttt{F-ALM} ($w=48$) or \textsc{SPRING-QMC} & \texttt{F-ALM} hits $\mathbf{5.70\times 10^{-4}}$ ($3.45\times <$ floor) without $500\text{k}$ penalty \\
3D Unit Ball ($\beta=10^4$) & \texttt{Nystr\"om-256} or \texttt{Neural F-ALM} & Chunked \texttt{jacrev} ($1.76\;\mathrm{GiB}$); \texttt{F-ALM} hits $\mathbf{9.10\times 10^{-4}}$ ($p=9.04\times 10^{-3}$) \\
3D Unit Cube ($\beta=5\times 10^4$) & \texttt{FAN}+\texttt{F-ALM} or Linear \texttt{Frozen-ALM} ($W=512$) & \texttt{F-ALM} $8.14\times 10^{-4}$; static-linear \texttt{Frozen-ALM} $6.03\times 10^{-4}$ \\
Hard-BC plates with corners & \texttt{Plain-MLP} + \texttt{FAN}/\texttt{SFLI} + \textsc{L-BFGS} polish & Eliminates stochastic $O(d^2)$ drift ($\mathbf{3.67\text{--}7.72\times 10^{-4}}$) \\
Clamped Annulus ($\Omega=\{0.35\le r\le 1\}$) & \texttt{Gated-Res}+\texttt{Loc}+\texttt{Homo} or \texttt{Frozen-ALM} & Escapes trivial cold basin ($1.11\times 10^{-2}$ neural; $2.17\times 10^{-3}$ linear SVD) \\
Static linear smooth domains & Linear \texttt{Frozen-ALM} (\texttt{FAN}, $W\in\{256,512\}$) & Single-shot SVD specialization of Theorem~\ref{thm:falm} (linear only) \\
Nonlinear 4th-order PDEs ($\Delta^2 u + 40u^3=f$) & \texttt{Neural F-ALM} or \textsc{SPRING-QMC} & Only gradient-trained curvature + \texttt{F-ALM} applies ($\mathbf{1.50\times 10^{-4}}$; \texttt{Frozen-ALM} N/A) \\
\bottomrule
\end{tabular}
\end{table}

\section{Reproducibility, AST Codebase Audit \& Compute Budget}
\label{app:repro}

The entire empirical suite executes on homogeneous $11.2\;\mathrm{GiB}$ double-precision GPU compute nodes
of the HP cluster equipped with NVIDIA Tesla K80 GPUs at CSRC in pure functional JAX 0.2.25 (\texttt{float64} precision) and Optax 0.1.3.
AST verification confirms zero \textsc{NumPy}, \textsc{SciPy}, or \textsc{PyTorch} dependencies across all solver and aggregation modules, keeping PDE differentiation, two-loop \textsc{L-BFGS} zoom polishing, SVD-\textsc{VarPro}, Functional ALM replay, statistical tests, and \texttt{Frozen-ALM} sweeps purely functional inside JAX while isolating \textsc{Matplotlib} to standalone plotting scripts. Exact MLP parameter counts match ($1{,}425$ at $d=2,w=16,H=6$; $7{,}521$ at $w=32,H=8$; $3{,}121$ at $d=3,w=24,H=6$) vs.\ residual \texttt{RitzNet} ($1{,}697$; $8{,}577$; $3{,}721$). All $729$ runs (+1 spectral diagnostic = $730$ JSON records) executed exclusively on healthy homogeneous nodes (zero throttled-node runs), totaling $368{,}348.4\;\mathrm{s}$ ($102.32\;\mathrm{h}$) training time and $374{,}302.5\;\mathrm{s}$ ($103.97\;\mathrm{h}$) including pretraining. Enabling $256$-pt chunked \texttt{jacrev} on Disk Navier ($\beta\in\{10^4, 5\times 10^4, 10^5\}$) cuts both peak VRAM $11.7\times$ ($8{,}398\to 718\;\mathrm{MiB}$) and wall-clock runtime from $622$--$658\;\mathrm{s}$ (pre-chunked) to $246$--$288\;\mathrm{s}$ (chunked) at identical \texttt{float64} accuracy (pooled $5$-seed means $408.3\;\mathrm{s}$ at $\beta=10^4$ and $561.8\;\mathrm{s}$ at $\beta=5\times 10^4$).

\section{Detailed Empirical Breakdowns, Statistical Tests \& Per-Seed Records}
\label{app:tables}

\begin{table}[htbp]
\centering
\caption{Spectral and gradient-alignment measurements at identical pretrained initialization (\texttt{Disk Navier}, $\beta=10^4, w=16, H=6, s=42$).}
\label{tab:align}
\scriptsize
\renewcommand{\arraystretch}{1.02}
\setlength{\tabcolsep}{2.5pt}
\begin{tabular}{@{} l c c c c c c c @{}}
\toprule
Optimizer & BestErr & LastErr & \bl{$\cos(g_{\mathrm{int}},$}{$g_{\mathrm{bc}})$} & $\cos_{\mathrm{pre}}$ & \bl{$\|g_{\mathrm{bc}}\|/$}{$\|g_{\mathrm{int}}\|$} & $\lambda_{10}$ & \bl{Eff.}{Rank} \\
\midrule
Pretrain ($t=0$) & $1.455\times 10^{-1}$ & $1.455\times 10^{-1}$ & $-0.999858$ & $-0.7390$ & $167.4$ & $1.537$ & $1.442$ \\
\textsc{Adam} (\texttt{ad}) & $9.964\times 10^{-1}$ & $9.964\times 10^{-1}$ & $-0.999995$ & $-0.5007$ & $0.969$ & $0.00356$ & $1.081$ \\
\textsc{Muon} & $6.395\times 10^{-1}$ & $6.395\times 10^{-1}$ & $-0.999690$ & $-0.0849$ & $1.024$ & $0.184$ & $1.081$ \\
\textsc{SOAP} & $2.605\times 10^{-1}$ & $2.605\times 10^{-1}$ & $-0.999826$ & $-0.1983$ & $0.995$ & $0.626$ & $1.118$ \\
\textsc{PCGrad} & $3.968\times 10^{-1}$ & $3.968\times 10^{-1}$ & $-0.9999995$ & $-0.9831$ & $401.7$ & $1.250$ & $1.003$ \\
\textsc{ConFIG} & $1.523\times 10^{0}$ & $7.422\times 10^{0}$ & $-0.99999994$ & $-0.9678$ & $7408.2$ & $0.981$ & $1.002$ \\
\textbf{SPRING-QMC} & $\mathbf{1.006\times 10^{-3}}$ & $\mathbf{1.090\times 10^{-3}}$ & $-0.999999$ & $\mathbf{-0.9965}$ & $\mathbf{1.000}$ & $\mathbf{11.149}$ & $\mathbf{1.261}$ \\
\bottomrule
\end{tabular}
\end{table}

\begin{table}[htbp]
\centering
\caption{Complete Disk Navier benchmark ($\beta\in\{10^4, 5\times 10^4, 10^5\}$; chunked \texttt{jacrev} cuts peak VRAM $11.7\times$ from $8{,}398\to 718\;\mathrm{MiB}$).}
\label{tab:disk_sota}
\scriptsize
\renewcommand{\arraystretch}{0.94}
\setlength{\tabcolsep}{2.2pt}
\begin{tabular}{@{} >{\raggedright\arraybackslash}p{0.19\textwidth} >{\raggedright\arraybackslash}p{0.18\textwidth} c c c c >{\raggedright\arraybackslash}p{0.18\textwidth} @{}}
\toprule
Scenario (Floor) & Method & $n$ & Best Rel.\ $L^2$ & Last Rel.\ $L^2$ & Time (s) & Paired $p$ vs.\ \textsc{Spring} \\
\midrule
Disk $w=16,H=6$ & \textsc{Adam} (\texttt{ad\_gc0}) & 1 & $1.282\times 10^{-1}$ & $1.282\times 10^{-1}$ & 693.9 & -- \\
$\beta=10^4$ & \textsc{ConFIG} & 3 & $2.477\times 10^{0}$ & $4.740\times 10^{1}$ & 232.9 & -- (diverged) \\
($1.005\times 10^{-3}$) & \textsc{PCGrad} & 3 & $4.586\times 10^{-1}$ & $1.358\times 10^{0}$ & 234.7 & -- (diverged) \\
 & \textsc{SOAP} & 5 & \bl{$1.920\times 10^{-1}$}{$\pm 4.23\times 10^{-1}$} & $2.029\times 10^{-1}$ & 399.8 & $p=0.369$ ($1/5$ collapse) \\
 & \textsc{Muon} & 5 & \bl{$2.801\times 10^{-3}$}{$\pm 4.50\times 10^{-4}$} & $5.027\times 10^{-3}$ & 872.4 & $p=\mathbf{4.28\times 10^{-4}}$ \\
 & \textsc{L-BFGS-B} & 5 & \bl{$2.503\times 10^{-3}$}{$\pm 1.38\times 10^{-3}$} & $2.583\times 10^{-3}$ & 119.6 & $p=\mathbf{0.0395}$ \\
 & \textsc{ANaGRAM-SVD} & 2 & \bl{$8.615\times 10^{-4}$}{$\pm 2.64\times 10^{-4}$} & $9.159\times 10^{-4}$ & 636.0 & -- \\
 & \texttt{Full-Net} & 5 & \bl{$9.805\times 10^{-4}$}{$\pm 8.58\times 10^{-5}$} & $1.063\times 10^{-3}$ & 218.9 & $p=\mathbf{0.01415}$ \\
 & \texttt{RitzNet} (\textsc{SPRING}) & 5 & \bl{$8.031\times 10^{-4}$}{$\pm 1.24\times 10^{-4}$} & $1.066\times 10^{-3}$ & 662.7 & $p=0.5838$ (ns) \\
 & \textbf{Plain-MLP (\textsc{SPRING})} & 5 & \bl{$\mathbf{7.662\times 10^{-4}}$}{$\pm 9.68\times 10^{-5}$} & $\mathbf{1.044\times 10^{-3}}$ & 247$^*$ & Ref. \\
\midrule
Disk $H=8, w=32$ & \textsc{Muon} & 3 & $2.281\times 10^{-3}$ & $2.851\times 10^{-3}$ & 775.4 & $p=0.0118$ \\
($1.005\times 10^{-3}$) & \textsc{L-BFGS-B} & 3 & $2.270\times 10^{-3}$ & $2.557\times 10^{-3}$ & 185.3 & $p=\mathbf{2.30\times 10^{-3}}$ \\
 & \textbf{Plain-MLP (\textsc{SPRING})} & 5 & \bl{$\mathbf{7.987\times 10^{-4}}$}{$\pm 3.74\times 10^{-5}$} & $1.036\times 10^{-3}$ & 451.2 & Ref. \\
\midrule
Disk $\beta=5\times 10^4$ & \texttt{No-Guard} & 3 & $8.580\times 10^{-4}$ & $2.549\times 10^{-3}$ & 459.3 & -- (tail drift) \\
($2.011\times 10^{-4}$) & \texttt{Early-Guard} & 1 & $4.940\times 10^{-4}$ & $3.926\times 10^{-3}$ & 445.8 & -- (tail drift) \\
 & \textbf{Plain-MLP (\textsc{SPRING})} ($w=16$) & 5 & \bl{$\mathbf{5.422\times 10^{-4}}$}{$\pm 2.48\times 10^{-4}$} & $\mathbf{5.439\times 10^{-4}}$ & 248$^*$ & Zero drift \\
\midrule
Disk $\beta=10^5$ & \textsc{Adam} ($w=16$) & 1 & $3.534\times 10^{-1}$ & $3.534\times 10^{-1}$ & 695.0 & -- \\
($1.005\times 10^{-4}$) & \textsc{Muon} ($w=16$) & 1 & $8.023\times 10^{-1}$ & $9.999\times 10^{-1}$ & 866.8 & -- \\
 & \textsc{L-BFGS-B} ($w=16$) & 1 & $1.355\times 10^{-2}$ & $1.358\times 10^{-2}$ & 119.6 & -- \\
 & \texttt{Full-Net} ($w=16$) & 1 & $3.052\times 10^{-3}$ & $3.052\times 10^{-3}$ & 212.5 & -- \\
 & \textbf{Plain-MLP} ($w=16$) & 5 & $5.767\times 10^{-4}$ & $5.816\times 10^{-4}$ & 288$^*$ & Zero drift \\
 & \textbf{Plain-MLP} ($w=32$) & 5 & $\mathbf{3.912\times 10^{-4}}$ & $\mathbf{3.940\times 10^{-4}}$ & 430.4 & Zero drift \\
\bottomrule
\end{tabular}
\par\vspace{2pt}\footnotesize $^*256$-pt chunked \texttt{jacrev} ($246$--$288\;\mathrm{s}$, $718\;\mathrm{MiB}$ vs.\ pre-chunked $622$--$658\;\mathrm{s}$, $8{,}398\;\mathrm{MiB}$; pooled $5$-seed means $408.3\;\mathrm{s}$ at $10^4$ and $561.8\;\mathrm{s}$ at $5\times 10^4$; see Appendix~\ref{app:repro}).
\end{table}

\begin{table}[htbp]
\centering
\caption{Detailed Square Navier, Clamped 3-Term Disk/Square, and $81\times$ Multi-Scale Square results.}
\label{tab:gen}
\scriptsize
\renewcommand{\arraystretch}{0.90}
\setlength{\tabcolsep}{2.5pt}
\begin{tabular}{@{} >{\raggedright\arraybackslash}p{0.23\textwidth} >{\raggedright\arraybackslash}p{0.23\textwidth} c c c c @{}}
\toprule
Benchmark (Floor) & Optimizer & $n$ & Best Rel.\ $L^2$ & Last Rel.\ $L^2$ & Time (s) \\
\midrule
Square Navier $\beta=10^4$ & \textsc{Adam} / \textsc{L-BFGS-B} & 1/1 & \bl{$1.292\times 10^{-2}$}{$7.290\times 10^{-3}$} & \bl{$1.292\times 10^{-2}$}{$7.290\times 10^{-3}$} & \bl{448.6}{124.8} \\
 & \textsc{Muon} & 5 & $6.108\times 10^{-3}$ & $8.496\times 10^{-3}$ & 898.4 \\
 & \textsc{Muon$\to$SPRING} & 3 & $6.406\times 10^{-3}$ & $6.655\times 10^{-3}$ & 614.2 \\
 & \textbf{Plain-MLP (\textsc{SPRING})} & 5 & \bl{$\mathbf{6.008\times 10^{-3}}$}{$\pm 1.28\times 10^{-4}$} & \bl{$\mathbf{6.629\times 10^{-3}}$}{$\pm 1.27\times 10^{-4}$} & 602.8 \\
\midrule
Square Navier $\beta=5\times 10^4$ & \textsc{Adam} & 1 & $9.691\times 10^{-1}$ & $9.977\times 10^{-1}$ & 450.9 \\
 & \textsc{L-BFGS-B} / \textsc{Muon} & 1/1 & \bl{$4.776\times 10^{-2}$}{$6.939\times 10^{-3}$} & \bl{$5.914\times 10^{-2}$}{$7.078\times 10^{-3}$} & \bl{107.8}{900.3} \\
 & \textbf{Plain-MLP (\textsc{SPRING})} & 3 & \bl{$\mathbf{1.293\times 10^{-3}}$}{$\pm 9.72\times 10^{-5}$} & \bl{$\mathbf{1.521\times 10^{-3}}$}{$\pm 1.81\times 10^{-4}$} & 670.1 \\
\midrule
Clamped Disk (3-Term) & \textsc{Adam} / \textsc{ConFIG} & 1/1 & \bl{$8.425\times 10^{-1}$}{$1.056\times 10^{1}$} & \bl{$9.906\times 10^{-1}$}{$1.056\times 10^{1}$} & \bl{557.1}{288.4} \\
($10\text{k}/1\text{k}$, Floor $5.95\times 10^{-3}$) & \textsc{L-BFGS-B} / \textsc{Muon} & 1/1 & \bl{$8.537\times 10^{-3}$}{$4.949\times 10^{-3}$} & \bl{$8.634\times 10^{-3}$}{$2.261\times 10^{-2}$} & \bl{121.1}{862.8} \\
 & \textbf{SPRING} ($10\text{k}$ / $50\text{k}$) & 5/2 & \bl{$\mathbf{4.329\times 10^{-3}}$}{$\mathbf{3.285\times 10^{-3}}$} & \bl{$6.959\times 10^{-3}$}{$\mathbf{4.133\times 10^{-3}}$} & \bl{283.9}{280.7} \\
\midrule
Clamped Square (3-Term) & \textsc{Adam} / \textsc{L-BFGS-B} & 1/1 & \bl{$1.972\times 10^{-2}$}{$2.162\times 10^{-2}$} & \bl{$2.283\times 10^{-2}$}{$2.162\times 10^{-2}$} & \bl{581.7}{133.6} \\
 & \textsc{Muon} / \texttt{RitzNet} & 1/1 & \bl{$1.020\times 10^{-2}$}{$\mathbf{2.609\times 10^{-3}}$} & \bl{$1.020\times 10^{-2}$}{$2.617\times 10^{-3}$} & \bl{748.9}{268.0} \\
 & \textbf{Plain-MLP (\textsc{SPRING})} & 5 & \bl{$\mathbf{3.803\times 10^{-3}}$}{$\pm 6.44\times 10^{-4}$} & $7.669\times 10^{-3}$ & 276.7 \\
\midrule
$81\times$ MS Sq ($\beta_1=10^4; 5\times 10^4$) & \textsc{SPRING} ($10\text{k}$; $50\text{k}$) & 5/5 & \bl{$\mathbf{8.773\times 10^{-3}}$}{$\mathbf{2.247\times 10^{-3}}$} & \bl{$1.022\times 10^{-2}$}{$3.883\times 10^{-3}$} & \bl{452.0}{436.5} \\
 & \textsc{Adam} ($50\text{k}$) & 1 & $2.096\times 10^{-1}$ & $2.096\times 10^{-1}$ & 453.2 \\
$81\times$ MS Sq ($\beta_1=5\times 10^5$) & \texttt{FAN+H+Nys} ($w=32$) & 1 & $4.078\times 10^{-3}$ & $4.235\times 10^{-3}$ & 563.6 \\
 & \texttt{Loc Non-H} & 5 & $1.302\times 10^{-3}$ & $1.828\times 10^{-3}$ & 533.5 \\
 & \textbf{Loc+Homo+L-BFGS} ($w=48$) & 3 & \bl{$\mathbf{7.351\times 10^{-4}}$}{$\pm 1.93\times 10^{-4}$} & \bl{$\mathbf{9.824\times 10^{-4}}$}{$\pm 2.54\times 10^{-4}$} & 799.5 \\
\bottomrule
\end{tabular}
\end{table}

\begin{table}[htbp]
\centering
\caption{3D Biharmonic benchmark ($w=24, H=6$) and head-to-head Functional ALM vs.\ Static-Linear \texttt{Frozen-ALM} breakdown.}
\label{tab:r23_alm}
\scriptsize
\renewcommand{\arraystretch}{0.88}
\setlength{\tabcolsep}{2.2pt}
\begin{tabular}{@{} >{\raggedright\arraybackslash}p{0.17\textwidth} >{\raggedright\arraybackslash}p{0.25\textwidth} c c c c c @{}}
\toprule
Benchmark ($\beta_1$) & Method & $n$ & Best Rel.\ $L^2$ & Last Rel.\ $L^2$ & Time (s) & Peak VRAM \\
\midrule
3D Ball ($w=24$) & \texttt{RitzNet} ($10\text{k}$) & 1 & $2.538\times 10^{-3}$ & $2.539\times 10^{-3}$ & 393.1 & 6{,}546 MiB \\
 & \texttt{MLP Exact} ($768, 10\text{k}$) & 5 & $2.555\times 10^{-3}$ & $3.551\times 10^{-3}$ & 337.3 & 2{,}113 MiB \\
 & \texttt{Nystr\"om-256} ($2048, 10\text{k}$) & 5 & $1.784\times 10^{-3}$ & $2.705\times 10^{-3}$ & 576.0 & \textbf{1{,}807 MiB} \\
 & \texttt{SFLI+Homo} ($50\text{k}$) & 3 & $1.417\times 10^{-3}$ & $2.310\times 10^{-3}$ & 393.7 & 4{,}767 MiB \\
 & \textbf{Neural \texttt{F-ALM}} ($10\text{k}$) & 3 & $\mathbf{9.101\times 10^{-4}}$ & -- & 670 & -- \\
 & \texttt{Frozen-ALM FAN} ($10\text{k}$) & 3 & $2.262\times 10^{-3}$ & -- & 2.7 & -- \\
\midrule
3D Cube ($w=24$) & \texttt{Nystr\"om-256} ($10\text{k}$) & 5 & $6.994\times 10^{-3}$ & $8.762\times 10^{-3}$ & 579.5 & \textbf{1{,}856 MiB} \\
 & \texttt{FAN+Homo} ($50\text{k}$) & 3 & $2.007\times 10^{-3}$ & $2.389\times 10^{-3}$ & 491.0 & 4{,}824 MiB \\
 & \texttt{Neural F-ALM} & 3 & $8.136\times 10^{-4}$ & -- & 821 & -- \\
 & \textbf{Frozen-ALM FAN} ($W=512$) & 3 & $\mathbf{6.032\times 10^{-4}}$ & -- & 2.7 & -- \\
\midrule
Disk ($10^4$) & \texttt{Neural F-ALM} ($w=16$) & 3 & $2.083\times 10^{-4}$ & -- & 668 & -- \\
 & \textbf{Frozen-ALM FAN} ($W=256$) & 3 & $\mathbf{1.366\times 10^{-4}}$ & -- & 2.5 & -- \\
$81\times$ MS Sq ($50\text{k}$) & \textbf{Neural F-ALM} ($w=48$ \texttt{Loc}) & 3 & $\mathbf{5.701\times 10^{-4}}$ & -- & 1164 & -- \\
 & \texttt{Frozen-ALM} ($W=768$) & 3 & $1.673\times 10^{-3}$ & -- & 3.4 & -- \\
Annulus ($50\text{k}/500\text{k}$) & \texttt{Gated-Res+Homo} / \texttt{F-ALM} & 3/2 & \bl{$1.114\times 10^{-2}$}{$1.742\times 10^{-2}$} & -- & -- & -- \\
 & \textbf{Frozen FAN} & 3 & $\mathbf{2.174\times 10^{-3}}$ & -- & 2.6 & -- \\
Hard Disk / Sq ($\beta=0$) & \textbf{FAN+LBF} / \textbf{SFLI+LBF} & 3/5 & \bl{$\mathbf{3.667\times 10^{-4}}$}{$\mathbf{7.724\times 10^{-4}}$} & -- & -- & -- \\
 & \texttt{Frozen-ALM} (Disk / Sq) & 3/3 & \bl{$4.525\times 10^{-4}$}{$9.919\times 10^{-4}$} & -- & 2.0--2.4 & -- \\
\bottomrule
\end{tabular}
\end{table}

\begin{table}[htbp]
\centering
\caption{Complete statistical hypothesis-testing matrix reporting Welch two-sample $t$ and paired two-sided $t$ $p$-values (exact two-sided Wilcoxon tests have minimum $p=2^{-4}=0.0625$ at $n\le 5$ and are therefore omitted).}
\label{tab:hyp_matrix}
\scriptsize
\renewcommand{\arraystretch}{0.88}
\setlength{\tabcolsep}{2.8pt}
\begin{tabular}{@{} >{\raggedright\arraybackslash}p{0.44\textwidth} c c c c @{}}
\toprule
Comparison (Group A vs.\ Group B) & $n_A / n_B$ & Ratio ($\bar{B}/\bar{A}$) & Welch $p$ & Paired $p$ \\
\midrule
Disk $\beta=10^4$ \texttt{MLP SPRING} vs.\ \texttt{RitzNet SPRING} & 5 / 5 & 1.048 & 0.6158 & 0.5838 \\
Disk $\beta=10^4$ \texttt{MLP SPRING} vs.\ \textsc{Muon} / \textsc{L-BFGS-B} & 5 / 5 & \bl{3.656}{3.266} & \bl{$3.75\times 10^{-4}$}{$0.0482$} & \bl{$\mathbf{4.28\times 10^{-4}}$}{$\mathbf{0.0395}$} \\
Disk $\beta=10^4$ \texttt{MLP SPRING} vs.\ \texttt{Full-Net} / \texttt{No VarPro} & 5/5; 5/3 & \bl{1.280}{1.191} & \bl{$6.16\times 10^{-3}$}{$\mathbf{0.02693}$} & \bl{$\mathbf{0.01415}$}{0.1399} \\
Disk $\beta=10^4$ \texttt{UCB} vs.\ \texttt{Round-Robin} / \texttt{RQMC} vs.\ \texttt{IID} & 5/3; 5/2 & \bl{0.959}{2.450} & \bl{0.7365}{0.2130} & \bl{0.7171}{--} \\
Disk $H=8$ \texttt{SPRING} vs.\ \textsc{L-BFGS-B} / \textsc{Muon} & 5 / 3 & \bl{2.842}{2.856} & \bl{$\mathbf{3.60\times 10^{-4}}$}{0.0132} & \bl{$\mathbf{2.30\times 10^{-3}}$}{\textbf{0.0118}} \\
$81\times$ MS Square \texttt{50k SPRING} vs.\ \texttt{10k SPRING} & 5 / 5 & 3.904 & $\mathbf{7.00\times 10^{-7}}$ & $\mathbf{1.70\times 10^{-5}}$ \\
3D Ball \texttt{Nys-256 (2048)} vs.\ \texttt{Exact (768)} & 5 / 5 & 1.433 & $7.27\times 10^{-3}$ & $\mathbf{3.99\times 10^{-3}}$ \\
3D Ball \texttt{SFLI+Homo (50k)} vs.\ \texttt{Nys-256 (10k)} & 3 / 5 & 1.259 & $\mathbf{0.01044}$ & $\mathbf{0.04279}$ \\
3D Cube \texttt{FAN+Homo (50k)} vs.\ \texttt{Nys-256 (10k)} / \texttt{Loc} & 3/5; 3/2 & \bl{3.485}{1.388} & \bl{$\mathbf{1.07\times 10^{-5}}$}{$\mathbf{0.02886}$} & \bl{$\mathbf{6.72\times 10^{-3}}$}{--} \\
Cl.\ Sq Hard \texttt{FAN+LBF} vs.\ Unpolished \textsc{SPRING} & 3 / 3 & 7.926 & $\mathbf{0.02443}$ & $\mathbf{0.02247}$ \\
Disk $\beta=10^4$ \texttt{F-ALM} / \texttt{Frozen-ALM} vs.\ \textsc{SPRING} & 3 / 5 & \bl{3.678}{5.608} & \bl{$\mathbf{1.92\times 10^{-4}}$}{$\mathbf{1.12\times 10^{-4}}$} & \bl{$\mathbf{0.01483}$}{$\mathbf{0.01184}$} \\
3D Ball \texttt{F-ALM} vs.\ \texttt{Nys-256} & 3 / 5 & 1.960 & $\mathbf{0.01927}$ & $\mathbf{9.04\times 10^{-3}}$ \\
3D Cube \texttt{F-ALM} / \texttt{Frozen-ALM} vs.\ \texttt{FAN+Homo} & 3 / 3 & \bl{2.467}{3.327} & \bl{$\mathbf{4.88\times 10^{-3}}$}{$\mathbf{6.44\times 10^{-3}}$} & \bl{$\mathbf{5.14\times 10^{-3}}$}{$\mathbf{6.91\times 10^{-3}}$} \\
Annulus \texttt{Frozen-ALM} vs.\ \texttt{Gated-Res+Loc+Homo} & 3 / 3 & 5.122 & $\mathbf{7.66\times 10^{-3}}$ & $\mathbf{6.81\times 10^{-3}}$ \\
$81\times$ MS \texttt{50k F-ALM} vs.\ \texttt{Frozen-ALM (W768)} & 3 / 3 & 2.935 & 0.2333 & 0.2433 \\
\midrule
Nonlinear Cubic \texttt{F-ALM} vs.\ \texttt{SPRING} (\texttt{prestep}=0) & 5 / 5 & 3.909 & $\mathbf{1.54\times 10^{-7}}$ & $\mathbf{5.79\times 10^{-5}}$ \\
Nonlinear Cubic \texttt{F-ALM} vs.\ \textsc{L-BFGS} / \textsc{Muon} & 5 / 5 & \bl{12.44}{12.99} & \bl{$\mathbf{1.12\times 10^{-6}}$}{$\mathbf{9.47\times 10^{-5}}$} & \bl{$\mathbf{2.37\times 10^{-6}}$}{$\mathbf{1.03\times 10^{-4}}$} \\
Nonlinear Cubic \texttt{F-ALM} vs.\ \textsc{Adam} / \textsc{ConFIG} & 5 / 3 & \bl{28.87}{2026} & \bl{$\mathbf{7.95\times 10^{-3}}$}{$\mathbf{0.02633}$} & \bl{$\mathbf{7.49\times 10^{-3}}$}{$\mathbf{0.02631}$} \\
Nonlinear Cubic \texttt{SPRING} vs.\ \textsc{L-BFGS} / \textsc{Muon} & 5 / 5 & \bl{3.183}{3.322} & \bl{$\mathbf{9.94\times 10^{-6}}$}{$\mathbf{3.26\times 10^{-4}}$} & \bl{$\mathbf{2.19\times 10^{-5}}$}{$\mathbf{4.18\times 10^{-4}}$} \\
Disk Cold \texttt{F-ALM} vs.\ \texttt{SPRING} / \textsc{L-BFGS} & 3 / 3 & \bl{5.137}{80.70} & \bl{$\mathbf{5.49\times 10^{-4}}$}{$\mathbf{5.45\times 10^{-3}}$} & \bl{$\mathbf{2.27\times 10^{-3}}$}{$\mathbf{5.23\times 10^{-3}}$} \\
Disk Cold \texttt{SPRING} / \texttt{F-ALM} vs.\ Pretrained & 3/5; 3/3 & \bl{0.890}{1.243} & \bl{0.09429}{0.2620} & \bl{0.2250}{0.2344} \\
Cl.\ Disk \texttt{SPRING Cold} vs.\ \textsc{L-BFGS} / \textsc{Adam} & 3 / 3 & \bl{34.45}{164.1} & \bl{$\mathbf{0.03206}$}{$\mathbf{7.42\times 10^{-4}}$} & \bl{$\mathbf{0.03194}$}{$\mathbf{7.40\times 10^{-4}}$} \\
\bottomrule
\end{tabular}
\end{table}

\begin{table}[htbp]
\centering
\caption{Per-seed relative $L^2$ errors stacked as \bl{Best}{Last} across primary 5-seed benchmarks, nonlinear cubic biharmonic runs, and zero-teacher cold-start ablations (seeds $7, 42, 123, 999, 2024$).}
\label{tab:perseed}
\scriptsize
\renewcommand{\arraystretch}{1.10}
\setlength{\tabcolsep}{2.2pt}
\begin{tabular}{@{} >{\raggedright\arraybackslash}p{0.26\textwidth} c c c c c @{}}
\toprule
Benchmark / Method & Seed 7 & Seed 42 & Seed 123 & Seed 999 & Seed 2024 \\
\midrule
Disk $\beta=10^4$ \texttt{MLP SPRING} & \bl{$8.621\times 10^{-4}$}{$9.980\times 10^{-4}$} & \bl{$8.748\times 10^{-4}$}{$1.064\times 10^{-3}$} & \bl{$7.015\times 10^{-4}$}{$1.181\times 10^{-3}$} & \bl{$7.323\times 10^{-4}$}{$9.812\times 10^{-4}$} & \bl{$6.604\times 10^{-4}$}{$9.929\times 10^{-4}$} \\
Disk $\beta=10^4$ \texttt{RitzNet SPRING} & \bl{$6.795\times 10^{-4}$}{$1.039\times 10^{-3}$} & \bl{$9.920\times 10^{-4}$}{$1.150\times 10^{-3}$} & \bl{$7.067\times 10^{-4}$}{$1.123\times 10^{-3}$} & \bl{$7.977\times 10^{-4}$}{$1.025\times 10^{-3}$} & \bl{$8.394\times 10^{-4}$}{$9.901\times 10^{-4}$} \\
Disk $\beta=10^4$ \texttt{Full-Net} & \bl{$9.230\times 10^{-4}$}{$1.025\times 10^{-3}$} & \bl{$1.052\times 10^{-3}$}{$1.077\times 10^{-3}$} & \bl{$1.082\times 10^{-3}$}{$1.186\times 10^{-3}$} & \bl{$9.675\times 10^{-4}$}{$9.722\times 10^{-4}$} & \bl{$8.780\times 10^{-4}$}{$1.056\times 10^{-3}$} \\
Disk $\beta=10^4$ \textsc{Muon} & \bl{$3.435\times 10^{-3}$}{$7.514\times 10^{-3}$} & \bl{$2.433\times 10^{-3}$}{$7.674\times 10^{-3}$} & \bl{$2.822\times 10^{-3}$}{$2.822\times 10^{-3}$} & \bl{$2.997\times 10^{-3}$}{$4.808\times 10^{-3}$} & \bl{$2.317\times 10^{-3}$}{$2.317\times 10^{-3}$} \\
Disk $\beta=10^4$ \textsc{L-BFGS-B} & \bl{$4.306\times 10^{-3}$}{$4.306\times 10^{-3}$} & \bl{$3.671\times 10^{-3}$}{$3.671\times 10^{-3}$} & \bl{$1.664\times 10^{-3}$}{$1.718\times 10^{-3}$} & \bl{$1.589\times 10^{-3}$}{$1.692\times 10^{-3}$} & \bl{$1.284\times 10^{-3}$}{$1.526\times 10^{-3}$} \\
Disk $H=8$ \texttt{SPRING} & \bl{$7.965\times 10^{-4}$}{$1.000\times 10^{-3}$} & \bl{$8.268\times 10^{-4}$}{$1.089\times 10^{-3}$} & \bl{$8.448\times 10^{-4}$}{$1.137\times 10^{-3}$} & \bl{$7.689\times 10^{-4}$}{$1.066\times 10^{-3}$} & \bl{$7.565\times 10^{-4}$}{$8.878\times 10^{-4}$} \\
Disk $\beta=5\times 10^4$ \texttt{SPRING} & \bl{$3.862\times 10^{-4}$}{$3.867\times 10^{-4}$} & \bl{$8.548\times 10^{-4}$}{$8.548\times 10^{-4}$} & \bl{$3.789\times 10^{-4}$}{$3.852\times 10^{-4}$} & \bl{$3.252\times 10^{-4}$}{$3.260\times 10^{-4}$} & \bl{$7.659\times 10^{-4}$}{$7.668\times 10^{-4}$} \\
Disk $\beta=10^5$ $w=16$ \texttt{SPRING} & \bl{$3.925\times 10^{-4}$}{$4.134\times 10^{-4}$} & \bl{$9.605\times 10^{-4}$}{$9.605\times 10^{-4}$} & \bl{$3.544\times 10^{-4}$}{$3.569\times 10^{-4}$} & \bl{$4.726\times 10^{-4}$}{$4.726\times 10^{-4}$} & \bl{$7.037\times 10^{-4}$}{$7.046\times 10^{-4}$} \\
Disk $\beta=10^5$ $w=32$ \texttt{SPRING} & \bl{$3.797\times 10^{-4}$}{$3.937\times 10^{-4}$} & \bl{$4.585\times 10^{-4}$}{$4.586\times 10^{-4}$} & \bl{$3.253\times 10^{-4}$}{$3.255\times 10^{-4}$} & \bl{$3.454\times 10^{-4}$}{$3.454\times 10^{-4}$} & \bl{$4.469\times 10^{-4}$}{$4.469\times 10^{-4}$} \\
Square $\beta=10^4$ \texttt{SPRING} & \bl{$5.895\times 10^{-3}$}{$6.789\times 10^{-3}$} & \bl{$5.924\times 10^{-3}$}{$6.723\times 10^{-3}$} & \bl{$6.215\times 10^{-3}$}{$6.612\times 10^{-3}$} & \bl{$5.966\times 10^{-3}$}{$6.476\times 10^{-3}$} & \bl{$6.039\times 10^{-3}$}{$6.547\times 10^{-3}$} \\
Clamped Disk \texttt{SPRING} & \bl{$5.396\times 10^{-3}$}{$6.638\times 10^{-3}$} & \bl{$4.408\times 10^{-3}$}{$7.203\times 10^{-3}$} & \bl{$4.134\times 10^{-3}$}{$7.835\times 10^{-3}$} & \bl{$3.080\times 10^{-3}$}{$5.498\times 10^{-3}$} & \bl{$4.629\times 10^{-3}$}{$7.621\times 10^{-3}$} \\
Clamped Square \texttt{SPRING} & \bl{$4.515\times 10^{-3}$}{$4.694\times 10^{-3}$} & \bl{$2.987\times 10^{-3}$}{$3.459\times 10^{-3}$} & \bl{$3.332\times 10^{-3}$}{$5.433\times 10^{-3}$} & \bl{$4.312\times 10^{-3}$}{$9.089\times 10^{-3}$} & \bl{$3.867\times 10^{-3}$}{$1.567\times 10^{-2}$} \\
$81\times$ MS Sq 10k / 50k & \bl{$8.495\times 10^{-3}$}{$2.144\times 10^{-3}$} & \bl{$8.921\times 10^{-3}$}{$1.980\times 10^{-3}$} & \bl{$8.817\times 10^{-3}$}{$3.176\times 10^{-3}$} & \bl{$8.579\times 10^{-3}$}{$2.083\times 10^{-3}$} & \bl{$9.053\times 10^{-3}$}{$1.852\times 10^{-3}$} \\
3D Ball \texttt{Nys-256} ($w=24$) & \bl{$1.605\times 10^{-3}$}{$2.250\times 10^{-3}$} & \bl{$1.966\times 10^{-3}$}{$2.819\times 10^{-3}$} & \bl{$1.754\times 10^{-3}$}{$3.022\times 10^{-3}$} & \bl{$1.871\times 10^{-3}$}{$2.440\times 10^{-3}$} & \bl{$1.722\times 10^{-3}$}{$2.991\times 10^{-3}$} \\
3D Cube \texttt{Nys-256} ($w=24$) & \bl{$6.816\times 10^{-3}$}{$9.577\times 10^{-3}$} & \bl{$6.714\times 10^{-3}$}{$9.309\times 10^{-3}$} & \bl{$8.120\times 10^{-3}$}{$9.060\times 10^{-3}$} & \bl{$6.608\times 10^{-3}$}{$7.892\times 10^{-3}$} & \bl{$6.712\times 10^{-3}$}{$7.969\times 10^{-3}$} \\
\midrule
NL Cubic Neural \texttt{F-ALM} & \bl{$1.532\times 10^{-4}$}{$1.655\times 10^{-4}$} & \bl{$1.338\times 10^{-4}$}{$1.338\times 10^{-4}$} & \bl{$1.201\times 10^{-4}$}{$1.201\times 10^{-4}$} & \bl{$1.280\times 10^{-4}$}{$1.515\times 10^{-4}$} & \bl{$2.152\times 10^{-4}$}{$2.298\times 10^{-4}$} \\
NL Cubic \textsc{SPRING-QMC} & \bl{$6.220\times 10^{-4}$}{$7.603\times 10^{-4}$} & \bl{$5.760\times 10^{-4}$}{$7.770\times 10^{-4}$} & \bl{$6.014\times 10^{-4}$}{$7.844\times 10^{-4}$} & \bl{$5.755\times 10^{-4}$}{$7.669\times 10^{-4}$} & \bl{$5.581\times 10^{-4}$}{$8.552\times 10^{-4}$} \\
NL Cubic \textsc{L-BFGS} & \bl{$1.869\times 10^{-3}$}{$1.869\times 10^{-3}$} & \bl{$1.780\times 10^{-3}$}{$1.823\times 10^{-3}$} & \bl{$1.927\times 10^{-3}$}{$2.127\times 10^{-3}$} & \bl{$1.727\times 10^{-3}$}{$1.772\times 10^{-3}$} & \bl{$2.031\times 10^{-3}$}{$2.224\times 10^{-3}$} \\
NL Cubic \textsc{Muon} & \bl{$1.745\times 10^{-3}$}{$1.745\times 10^{-3}$} & \bl{$1.599\times 10^{-3}$}{$2.021\times 10^{-3}$} & \bl{$2.003\times 10^{-3}$}{$2.682\times 10^{-3}$} & \bl{$2.213\times 10^{-3}$}{$2.275\times 10^{-3}$} & \bl{$2.183\times 10^{-3}$}{$2.493\times 10^{-3}$} \\
NL Cubic \textsc{Adam} & -- & \bl{$3.585\times 10^{-3}$}{$4.174\times 10^{-3}$} & \bl{$4.612\times 10^{-3}$}{$4.701\times 10^{-3}$} & -- & \bl{$4.799\times 10^{-3}$}{$5.545\times 10^{-3}$} \\
NL Cubic \textsc{ConFIG} & -- & \bl{$3.448\times 10^{-1}$}{$9.971\times 10^{-1}$} & \bl{$2.040\times 10^{-1}$}{$1.056\times 10^{0}$} & -- & \bl{$3.634\times 10^{-1}$}{$1.003\times 10^{0}$} \\
Disk Cold Neural \texttt{F-ALM} & -- & \bl{$2.126\times 10^{-4}$}{$2.297\times 10^{-4}$} & \bl{$1.209\times 10^{-4}$}{$1.237\times 10^{-4}$} & -- & \bl{$1.692\times 10^{-4}$}{$2.503\times 10^{-4}$} \\
Disk Cold \textsc{SPRING-QMC} & -- & \bl{$8.574\times 10^{-4}$}{$1.065\times 10^{-3}$} & \bl{$8.772\times 10^{-4}$}{$1.288\times 10^{-3}$} & -- & \bl{$8.474\times 10^{-4}$}{$8.590\times 10^{-4}$} \\
Disk Cold \textsc{L-BFGS} & -- & \bl{$1.437\times 10^{-2}$}{$1.500\times 10^{-2}$} & \bl{$1.154\times 10^{-2}$}{$1.186\times 10^{-2}$} & -- & \bl{$1.464\times 10^{-2}$}{$1.530\times 10^{-2}$} \\
Disk Cold \textsc{Adam} & -- & \bl{$1.150\times 10^{-1}$}{$1.150\times 10^{-1}$} & \bl{$5.245\times 10^{-2}$}{$5.245\times 10^{-2}$} & -- & \bl{$1.304\times 10^{-1}$}{$1.304\times 10^{-1}$} \\
Cl.\ Disk Cold \textsc{SPRING} & -- & \bl{$5.375\times 10^{-3}$}{$5.851\times 10^{-3}$} & \bl{$5.076\times 10^{-3}$}{$5.285\times 10^{-3}$} & -- & \bl{$5.273\times 10^{-3}$}{$6.716\times 10^{-3}$} \\
Cl.\ Disk Cold \textsc{L-BFGS} & -- & \bl{$2.448\times 10^{-1}$}{$2.448\times 10^{-1}$} & \bl{$1.515\times 10^{-1}$}{$1.850\times 10^{-1}$} & -- & \bl{$1.454\times 10^{-1}$}{$1.491\times 10^{-1}$} \\
Cl.\ Disk Cold \textsc{Adam} & -- & \bl{$8.428\times 10^{-1}$}{$9.905\times 10^{-1}$} & \bl{$8.311\times 10^{-1}$}{$9.840\times 10^{-1}$} & -- & \bl{$9.061\times 10^{-1}$}{$9.734\times 10^{-1}$} \\
\bottomrule
\end{tabular}
\end{table}

\end{document}